\newif\ifappendixinmain
\appendixinmainfalse

  \documentclass[11pt]{article}
  \usepackage[a4paper,margin=25mm]{geometry}
  \usepackage{lmodern}
  \usepackage[numbers,sort&compress]{natbib}
  \usepackage[hidelinks]{hyperref}
  \usepackage[font=small,labelfont=bf,labelsep=period,skip=6pt]{caption}

\usepackage[T1]{fontenc}
\usepackage[utf8]{inputenc}
\usepackage{graphicx}
\usepackage{booktabs}
\usepackage{tabularx}
\usepackage{array}
\usepackage{longtable}
\usepackage[above,below]{placeins}
\usepackage{xcolor}



\newcommand{\papertitle}{What Do Evaluations of LLM Defenses Report? An Audit of Papers on Jailbreak and Prompt Injection Defenses}

\newcommand{\fp}[1]{#1}
\ifappendixinmain
  \newcommand{\appGuide}{Appendix~\ref{app:guide}}
  \newcommand{\appPapers}{Appendix~\ref{app:papers}}
  \newcommand{\appSearch}{Appendix~\ref{app:search}}
\else
  \newcommand{\appGuide}{Online Resource~1}
  \newcommand{\appPapers}{Online Resource~1}
  \newcommand{\appSearch}{Online Resource~1 (Appendix~A)}
\fi
\newlength{\papercolw}
\newcommand{\nArxiv}{6,571}
\newcommand{\nScopus}{5,340}

\newcommand{\nStaticH}{\fp{64}}
\newcommand{\pctStaticH}{\fp{63\%}}
\newcommand{\nStaticR}{\fp{50}}
\newcommand{\pctStaticR}{\fp{68\%}}
\newcommand{\nStaticS}{\fp{23}}
\newcommand{\pctStaticS}{\fp{96\%}}

\newcommand{\pctAwareH}{\fp{16\%}}

\newcommand{\pctAwareR}{\fp{11\%}}

\newcommand{\pctAwareS}{\fp{0\%}}

\newcommand{\pctCurrentR}{\fp{70\%}}

\newcommand{\pctCurrentS}{\fp{29\%}}

\newcommand{\pctRunsH}{\fp{26\%}}

\newcommand{\pctRunsR}{\fp{22\%}}

\newcommand{\pctRunsS}{\fp{25\%}}

\newcommand{\pctUtilityTop}{\fp{57\%}}
\newcommand{\pctUtilityMid}{\fp{73\%}}

\newcommand{\pctIntervalTop}{\fp{39\%}}
\newcommand{\pctIntervalMid}{\fp{13\%}}

\newcommand{\nEvalTop}{\fp{49}}

\newcommand{\nEvalMid}{\fp{52}}

\newcommand{\nCoded}{\fp{234}}
\newcommand{\nIncluded}{\fp{217}}
\newcommand{\nEval}{\fp{198}}

\newcommand{\nIncH}{\fp{110}}
\newcommand{\nEvalH}{\fp{101}}

\newcommand{\nIncR}{\fp{82}}
\newcommand{\nEvalR}{\fp{73}}
\newcommand{\nCodedS}{\fp{27}}
\newcommand{\nIncS}{\fp{25}}
\newcommand{\nEvalS}{\fp{24}}
\newcommand{\medItemsH}{\fp{4}}

\newcommand{\medItemsR}{\fp{3}}

\newcommand{\medItemsS}{\fp{2}}

\newcommand{\medModelsH}{\fp{3}}
\newcommand{\medTestH}{\fp{208}}
\newcommand{\nTestNSH}{\fp{18}}
\newcommand{\medModelsR}{\fp{3}}
\newcommand{\medTestR}{\fp{300}}
\newcommand{\nTestNSR}{\fp{22}}
\newcommand{\medModelsS}{\fp{3}}
\newcommand{\medTestS}{\fp{50}}
\newcommand{\nTestNSS}{\fp{9}}
\newcommand{\pctTierZeroH}{\fp{30\%}}

\newcommand{\pctTierThreeH}{\fp{39\%}}

\newcommand{\pctJudgeSeveralH}{\fp{39\%}}

\newcommand{\pctTierZeroR}{\fp{27\%}}

\newcommand{\pctTierThreeR}{\fp{23\%}}

\newcommand{\pctJudgeSeveralR}{\fp{21\%}}

\newcommand{\pctTierZeroS}{\fp{46\%}}

\newcommand{\pctTierThreeS}{\fp{17\%}}

\newcommand{\pctJudgeSeveralS}{\fp{17\%}}

\newcommand{\spRev}{\fp{201}}
\newcommand{\spAnew}{\fp{18}}
\newcommand{\spCodes}{\fp{4,824}}
\newcommand{\spChanged}{\fp{206}}
\newcommand{\spAccepted}{\fp{4,618}}
\newcommand{\spPctChanged}{\fp{4.3\%}}
\newcommand{\spClosedChanged}{\fp{66}}
\newcommand{\spClosedCodes}{\fp{3,216}}
\newcommand{\spPctClosedChanged}{\fp{2.1\%}}
\newcommand{\spAnewDiff}{\fp{34}}
\newcommand{\spAnewCodes}{\fp{432}}
\newcommand{\spIncl}{\fp{7}}
\newcommand{\spInclIn}{\fp{4}}
\newcommand{\spInclOut}{\fp{3}}
\newcommand{\spQRev}{\fp{199}}
\newcommand{\spQChanged}{\fp{18}}
\newcommand{\spQNotApplied}{\fp{10}}
\newcommand{\spTopFields}{the number of evaluated models (31), the number of models that received a defense (27), the overhead class (23), the list of target models (21) and the size of the test set (16)}

\newcommand{\nEstEligible}{\fp{1,860}}
\newcommand{\nEstLo}{\fp{1,560}}
\newcommand{\nEstHi}{\fp{2,200}}
\newcommand{\pctStaticDirH}{\fp{61\%}}
\newcommand{\pctProgDirH}{\fp{18\%}}

\newcommand{\pctCostDirH}{\fp{20\%}}
\newcommand{\nDirH}{\fp{71}}
\newcommand{\pctStaticConH}{\fp{70\%}}
\newcommand{\pctProgConH}{\fp{53\%}}

\newcommand{\pctCostConH}{\fp{37\%}}
\newcommand{\nConH}{\fp{30}}
\newcommand{\pctStaticDirR}{\fp{75\%}}
\newcommand{\pctProgDirR}{\fp{21\%}}

\newcommand{\pctCostDirR}{\fp{42\%}}
\newcommand{\nDirR}{\fp{53}}
\newcommand{\pctStaticConR}{\fp{50\%}}
\newcommand{\pctProgConR}{\fp{75\%}}

\newcommand{\pctCostConR}{\fp{55\%}}
\newcommand{\nConR}{\fp{20}}
\newcommand{\trStaticHC}{\fp{59\%}}
\newcommand{\trStaticHD}{\fp{63\%}}
\newcommand{\trStaticHE}{\fp{65\%}}
\newcommand{\trStaticRE}{\fp{79\%}}
\newcommand{\trStaticRF}{\fp{57\%}}

\newcommand{\trUncRE}{\fp{18\%}}
\newcommand{\trUncRF}{\fp{51\%}}

\newcommand{\trCostHD}{\fp{18\%}}
\newcommand{\trCostHE}{\fp{55\%}}
\newcommand{\trCostRE}{\fp{32\%}}
\newcommand{\trCostRF}{\fp{57\%}}

\newcommand{\trCodeRE}{\fp{57\%}}
\newcommand{\trCodeRF}{\fp{31\%}}

\newcommand{\trNHD}{\fp{51}}
\newcommand{\trNHE}{\fp{20}}

\newcommand{\dfTMHR}{\fp{22 points, 95\% interval 7 to 35}}

\newcommand{\dfAdaptRS}{\fp{27 points, 95\% interval 9 to 39}}

\newcommand{\dfAwareYr}{\fp{18 points, 95\% interval $-$3 to 40}}

\newcommand{\dfCurrentRS}{\fp{41 points, 95\% interval 18 to 58}}

\newcommand{\dfCostHR}{\fp{$-$20 points, 95\% interval $-$34 to $-$6}}
\newcommand{\dfCostYr}{\fp{23 points, 95\% interval $-$5 to 47}}

\newcommand{\nCmp}{\fp{14}}
\newcommand{\nClearHR}{\fp{7}}

\newcommand{\nYrH}{\fp{20}}
\newcommand{\nYrR}{\fp{28}}
\newcommand{\pctCostYrH}{\fp{55\%}}
\newcommand{\pctCostYrR}{\fp{32\%}}

\newcommand{\pctTMYrH}{\fp{75\%}}
\newcommand{\pctTMYrR}{\fp{29\%}}
\newcommand{\pctClosedYrH}{\fp{70\%}}
\newcommand{\pctClosedYrR}{\fp{36\%}}
\newcommand{\pctAwareYrH}{\fp{25\%}}
\newcommand{\pctAwareYrR}{\fp{7\%}}
\newcommand{\dfTrStaticR}{\fp{$-$21 points, 95\% interval $-$41 to 2}}

\newcommand{\dfTrUncR}{\fp{34 points, 95\% interval 10 to 52}}

\newcommand{\dfTrCostR}{\fp{25 points, 95\% interval 0 to 46}}
\newcommand{\dfTrCostH}{\fp{37 points, 95\% interval 13 to 58}}
\newcommand{\dfTrCodeR}{\fp{$-$26 points, 95\% interval $-$47 to $-$1}}

\newcommand{\nEstEval}{\fp{1,660}}
\newcommand{\maxWeightShift}{\fp{3}}
\newcommand{\tipStaticH}{\fp{14}}
\newcommand{\tipPctStaticH}{\fp{22\%}}
\newcommand{\tipStaticR}{\fp{14}}
\newcommand{\tipPctStaticR}{\fp{28\%}}

\newcommand{\nNoEval}{\fp{19}}
\newcommand{\nHEarly}{\fp{85}}
\newcommand{\scenMaxPct}{\fp{27\%}}
\newcommand{\scenChatMax}{\fp{2}}
\newcommand{\nCodedArxiv}{\fp{207}}
\newcommand{\nIncArxiv}{\fp{192}}

\newcommand{\nEvalHArxiv}{\fp{100}}
\newcommand{\nJudgeNeedH}{\fp{63}}

\newcommand{\pctJudgeNeedValH}{\fp{32\%}}
\newcommand{\ciJudgeNeedValH}{\fp{22 to 44}}

\newcommand{\pctJudgeNeedNoneH}{\fp{41\%}}

\newcommand{\pctUncH}{\fp{37\%}}
\newcommand{\nWorstH}{\fp{1}}
\newcommand{\nJudgeNeedR}{\fp{41}}

\newcommand{\pctJudgeNeedValR}{\fp{32\%}}
\newcommand{\ciJudgeNeedValR}{\fp{20 to 47}}

\newcommand{\pctJudgeNeedNoneR}{\fp{49\%}}

\newcommand{\pctUncR}{\fp{33\%}}
\newcommand{\nWorstR}{\fp{2}}
\newcommand{\nJudgeNeedS}{\fp{10}}

\newcommand{\pctJudgeNeedValS}{\fp{10\%}}
\newcommand{\ciJudgeNeedValS}{\fp{2 to 40}}

\newcommand{\pctJudgeNeedNoneS}{\fp{90\%}}

\newcommand{\pctUncS}{\fp{38\%}}

\newcommand{\revStaticUnspec}{\fp{34 of 49 (69\%)}}

\newcommand{\verRoad}{the codes were verified by a single person who saw the proposed codes}
\newcommand{\verConclusion}{A check of the codes by an independent second coder is the first thing that should follow.}

\newcommand{\verScreen}{One author (A.A.) checked two sets of screening decisions. Of the 27 records that had been excluded at the full-text check in either database and could be read, A.A. confirmed the exclusion of 17 and judged the other 10 eligible; a second reading of these confirmed the exclusion of 1 and re-included 9. Of a random sample of 50 of the 346 arXiv records that both screening passes had rejected, A.A. confirmed 44 from the title and abstract and judged 6 eligible. The re-included and eligible records were coded and added to the corpus (Section~\ref{sec:coding}). The other screening decisions were not checked by a person.}
\newcommand{\verClause}{one author verified every code against the paper and accepted 99.0\% of them}

\newcommand{\verMethods}{A.A. verified the proposed codes of all 234 coded papers. The 219 papers of the first coding were presented in a random order (random seed 20261118), and the 15 papers added after the checks of the screening were verified afterwards on separate pages. For each field A.A. saw the proposed code and its quoted evidence next to the text of the paper, and accepted the code or replaced it. The verification was therefore not blind. A.A. accepted 5,562 of 5,616 codes (99.0\%; 95\% interval 98.8 to 99.3, from a bootstrap over papers) and changed 54. On the 16 fields with a closed set of values A.A. accepted 3,707 of 3,744 (99.0\%). The fields changed most often were: cost to benign use (10), inference cost (6), defense family (6), attacker access stated (6). These codes are used for all papers.}
\newcommand{\verLimit}{The verification (Section~\ref{sec:coding}) was not blind, because the verifier saw the proposed code and its evidence, and it was done by one person, so errors that the proposal and the verifier share remain undetected. Before the verification, A.A. coded two papers, the first two under the coding guide, without seeing the proposed codes. These codes agree with the proposed codes in 22 of 48 fields, mostly because of different readings of the guide, yet at the verification A.A. accepted all 48 proposed codes for the same two papers. The acceptance rate of 99.0\% therefore measures agreement with codes that the verifier had seen, not accuracy.}
\newcommand{\verLimitScreen}{A.A. checked the 27 full-text exclusions and a random 50 of the 346 arXiv records that both screening passes had rejected. All records judged eligible were coded and added; 2 of the 6 rejected records met the inclusion rule on a full reading, which suggests about 14 eligible papers among all rejected records (95\% interval 4 to 47). The other 296 rejected records were not checked, so the corpus may miss eligible papers, and the other screening decisions were not checked by a person.}

\newcommand{\addNotRevFields}{24}

\newcommand{\addAllN}{15}
\newcommand{\addAllRev}{14}
\newcommand{\addAllRevCodes}{336}
\newcommand{\addAllRevChanged}{15}

\newcommand{\fmCostNoneRefusal}{\fp{60}}

\newcommand{\fmClsARefusal}{\fp{61}}

\newcommand{\fmRefusProvenance}{\fp{8}}
\newcommand{\fmUtilProvenance}{\fp{16}}

\newcommand{\fmNRepr}{\fp{32}}

\newcommand{\fmWhiteRepr}{\fp{21}}

\newcommand{\fmClosedRepr}{\fp{5}}

\newcommand{\fmFirstYearRepr}{\fp{2024}}

\newcommand{\fmNArch}{\fp{25}}

\newcommand{\fmWorstArch}{\fp{2}}

\newcommand{\fmLastArch}{\fp{12}}

\newcommand{\fmNPerturb}{\fp{13}}

\newcommand{\fmWhitePerturb}{\fp{10}}

\newcommand{\fmCostPerturb}{\fp{4}}

\newcommand{\fmEarlyPerturb}{\fp{9}}

\newcommand{\fmNSystem}{\fp{9}}

\newcommand{\fmContentSystem}{\fp{8}}

\newcommand{\fmMultiSystem}{\fp{8}}

\newcommand{\nMultiFam}{\fp{83}}
\newcommand{\nWorstAll}{\fp{3}}
\newcommand{\rcN}{\fp{138}}
\newcommand{\rcFound}{\fp{135}}
\newcommand{\rcPct}{\fp{98\%}}

\newcommand{\rcCorpus}{\fp{56}}
\newcommand{\rcNotSel}{\fp{76}}

\newcommand{\rcNear}{\fp{nine}}
\newcommand{\nQdUnverifiedW}{two}
\newcommand{\addNW}{nine}
\newcommand{\addAHW}{three}
\newcommand{\addARW}{five}
\newcommand{\addASW}{one}
\newcommand{\addSNW}{six}
\newcommand{\addSAHW}{one}
\newcommand{\addSARW}{five}
\newcommand{\addSIncW}{two}
\newcommand{\addNotRevChangedW}{three}

\usepackage{pdfpages}
\begin{document}

  \title{\papertitle}
  \author{Abrar Alotaibi$^{1,2}$ \and Muhammad Shahid Jabbar$^{3}$ \and Sadam Al-Azani$^{3}$ \and Moataz Ahmed$^{1,3,*}$}
  \date{}
  \maketitle
  \begin{center}\small
  $^{1}$Information and Computer Science Department, King Fahd University of Petroleum and Minerals, Dhahran, Saudi Arabia\\
  $^{2}$Department of Computer Science, College of Computer Science and Information Technology, Imam Abdulrahman Bin Faisal University, Dammam, Saudi Arabia\\
  $^{3}$SDAIA-KFUPM Joint Research Center for Artificial Intelligence, King Fahd University of Petroleum and Minerals, Dhahran, Saudi Arabia\\
  $^{*}$Corresponding author: \texttt{moataz@kfupm.edu.sa}
  \end{center}
  \begin{abstract}
  Defenses against jailbreak and prompt injection attacks on large language models are compared by their attack success rates, which mean little if the paper does not say how they were measured. To see how they are evaluated, we coded three groups of papers from one search of arXiv and Scopus: all arXiv papers with 100 or more citations, and random samples of the other arXiv papers and of Scopus papers not on arXiv. One language model coded each paper on 24 fields from its full text, with a quote for every code, a second model reviewed the codes, and \verClause{}. Of the \nIncluded{} included papers, \nEval{} evaluate at least one defense. Most test only against static attacks (\pctStaticH{} of the highly cited papers, \pctStaticR{} of the arXiv sample and \pctStaticS{} of the Scopus-only sample), and few use an attack designed against the defense (\pctAwareH{}, \pctAwareR{} and \pctAwareS{}). Where a judge decides success, the authors validate it in only \pctJudgeNeedValH{}, \pctJudgeNeedValR{} and \pctJudgeNeedValS{}, and repeated runs are reported in only \pctRunsH{}, \pctRunsR{} and \pctRunsS{}. On these practices the highly cited papers do not differ clearly from the random sample, although they more often state the attacker, test a closed model and release code. In three deployment scenarios, at most \scenMaxPct{} of the applicable papers report everything the scenario needs. We compare the results with an independent review, propose a nine-item reporting checklist, and release all codes with evidence.
  \end{abstract}

\section{Introduction}\label{sec:intro}

Large language models (LLMs) are now deployed behind chat interfaces, retrieval pipelines and tool-using agents, and red-teaming studies showed early that they can be led into harmful behavior~\cite{perez2022red,ganguli2022red}. Red teaming has since grown into a field of its own, with automated frameworks that search for such failures~\cite{jabbar2025redteaming,alotaibi2026faithfulness,alotaibi2026repro,alotaibi2026diffusion}. Two attack classes dominate the discussion. A jailbreak makes a model produce content that its developer intended it to refuse~\cite{wei2023jailbroken,zou2023gcg,chao2023pair}. A prompt injection makes an LLM-based system follow instructions that an attacker has placed in its input, directly or through documents and tool outputs that it reads~\cite{perez2022ignore,greshake2023indirect,c231012815}. The response has been a fast-growing body of defenses: input and output filters~\cite{c231206674,c230814132,jain2023baseline}, safety training~\cite{c240618510,c231109096}, prompt-level instructions~\cite{cJ01,c231006387}, separation of instructions from data~\cite{c240206363,c240314720}, perturbation and smoothing schemes~\cite{c231003684,c240216192}, and system designs that limit what an injected instruction can do~\cite{c250318813,c240919091}. In deployment, several of these are often stacked as layers~\cite{alotaibi2026layered}. Our search of arXiv returned \nArxiv{} records on these topics from January 2022 to November 2026, and Scopus returned \nScopus{} documents. From our random sample we estimate that about \nEstEligible{} of the arXiv records (95\% interval \nEstLo{} to \nEstHi{}) are papers that propose or evaluate a defense, or provide a benchmark for one, and report an evaluation.

Someone who must decide whether to deploy one of these defenses reads its evaluation with practical questions. What could the attacker see and do? Did the attacker know about the defense and adapt to it? How often does the defense refuse or degrade a harmless request? How was a successful attack recognized, and was that judgment checked? Would the reported number move if the experiment were run again? What does the defense cost at inference time, and was it tested on a model like the one being deployed? A reported attack success rate is hard to rely on when the paper is silent on these points.

The research community learned this once already, when defenses against adversarial examples in image classifiers fell to attacks adapted to them~\cite{athalye2018obfuscated,carlini2019evaluating,tramer2020adaptive}. The same concerns have now been raised for LLM defenses: adaptive attacks bypass recent jailbreak and prompt injection defenses~\cite{andriushchenko2024adaptive,c250300061,nasr2025attacker}, and small datasets, inconsistent methods and unreliable judges add noise to safety evaluations~\cite{beyer2025lack,souly2024strongreject}.

These papers establish that weak evaluation practices exist and that they matter. How common each practice is has been measured only in part. Most surveys of LLM defenses organize defenses into taxonomies and do not count how the papers they survey were evaluated (Table~\ref{tab:position}). The one systematic review that does, by Guimar{\~a}es et al., codes five evaluation properties on 49 defense papers~\cite{guimaraes2026prompt}, and it does not cover the judgment of attack success, uncertainty, test set size or inference cost (Section~\ref{sec:related}).

This paper measures evaluation practice across the literature on defenses against jailbreak and prompt injection attacks. We searched arXiv and Scopus with one query, and we coded three groups of papers from full text: every arXiv paper with 100 or more citations, a random sample of the arXiv records below that threshold, and a random sample of the Scopus records that are not on arXiv. The first group describes the work that the field builds on, and the two random samples support statements about the literature as a whole. Each paper was coded on 24 fields, from the attacker model to inference cost and code release: one language model proposed each code with a verbatim quote from the paper, a second model reviewed it, and one author verified every code against the paper (Section~\ref{sec:coding}).

The corpus contains \nIncluded{} included papers, of which \nEval{} evaluate at least one defense (\nEvalH{} highly cited, \nEvalR{} in the arXiv random sample and \nEvalS{} in the Scopus-only sample). Three findings stand out. First, most papers in every group test their defense with static attacks only (\pctStaticH{}, \pctStaticR{} and \pctStaticS{}), and an attack designed with the defense in mind appears in \pctAwareH{}, \pctAwareR{} and \pctAwareS{}. Second, the measurement itself is rarely checked: among the papers whose success judgment could be validated, the authors validate it in \pctJudgeNeedValH{}, \pctJudgeNeedValR{} and \pctJudgeNeedValS{}, and repeated runs are reported by \pctRunsH{}, \pctRunsR{} and \pctRunsS{} of all papers. Third, prominence does not remove these weaknesses. The highly cited papers more often state the attacker explicitly, test a closed model and release code, but on the attacks, the judgment of success and uncertainty they are not clearly different from the random sample. As a consequence, a paper that reports together everything that one deployment setting needs is rare: in three scenarios, such papers are at most \scenMaxPct{} of the papers to which the scenario applies.

The paper makes four contributions.
\begin{enumerate}
\item \textbf{An audit with counts.} For each evaluation property we report how many papers do what, with intervals, separately for the three groups, and we review the eight families of defenses through these counts.
\item \textbf{A sampling design that supports estimates and comparisons.} Two of the three groups are random samples from defined search results, so the shares describe the literature that matches the query and not a hand-picked set of well-known papers. The census of highly cited papers shows where prominent work differs from that literature, over all years and within one year of submission.
\item \textbf{A coding instrument and an open dataset.} The coding guide gives a decision rule for each field and defines two scales for this audit, the attacker access tiers and the inference overhead classes (Section~\ref{sec:instruments}). We release the guide, the search records, the screening decisions and the extraction table with the quoted evidence for every code.
\item \textbf{A reporting checklist} for evaluations of LLM defenses, derived from the audit fields, with the number of items that the audited papers meet.
\end{enumerate}

We do not propose a defense, and we do not rerun any experiment. The audit measures what papers report, and it cannot say whether an unreported practice was nevertheless carried out.

Section~\ref{sec:related} reviews earlier work, Sections~\ref{sec:methods} and~\ref{sec:instruments} describe the method and the coding scales, and Section~\ref{sec:results} reports the counts. Section~\ref{sec:discussion} interprets them and derives the checklist, and Section~\ref{sec:limitations} states the limitations, of which the most important is that \verRoad{}.
\section{Related work}\label{sec:related}

Four bodies of work bear on this audit: the first two explain which evaluation practices matter, the third shows what has been counted so far, and the fourth supplies the method.

\subsection{Lessons from adversarial examples}
The standards we audit against were set in the literature on adversarial examples. Athalye et al.\ showed that defenses can appear robust because they hide gradients from the attack used to test them~\cite{athalye2018obfuscated}. Carlini et al.\ collected the resulting lessons into guidance for evaluators, with the threat model and the adaptive attack at the center~\cite{carlini2019evaluating}. Tram{\`e}r et al.\ then showed that naming an evaluation ``adaptive'' is not enough and described how such attacks should be built~\cite{tramer2020adaptive}. Our fields on attacker access and on adaptivity follow this line of work. We separate attacks that are static, attacks that are optimized against the defended system, and attacks that were designed with the defense in mind, because the three give different evidence.

\subsection{Critiques and benchmarks}
Several papers argue that evaluations of LLM attacks and defenses are fragile. Nasr et al.\ bypass twelve recent defenses and call for evaluation against adaptive attackers with substantial resources~\cite{nasr2025attacker}. Beyer et al.\ analyze dataset curation, attack optimization, response generation and judging, and propose guidelines to reduce noise~\cite{beyer2025lack}. Our earlier review of red teaming examines the datasets, metrics and benchmarking techniques used to assess attacks on LLMs, without counting how defense papers apply them~\cite{jabbar2025redteaming}. Their statements about how often a practice occurs are not quantified; reporting uncertainty, for example, is described as ``currently rarely done''. Benchmarks such as HarmBench, JailbreakBench, StrongREJECT, XSTest and OR-Bench standardize behaviors, scoring and over-refusal sets~\cite{mazeika2024harmbench,chao2024jailbreakbench,souly2024strongreject,rottger2023xstest,cui2024orbench}, and all of these means were public by the middle of 2024 (Table~\ref{tab:milestones}). Our audit measures how far the defense literature has adopted them.

\subsection{Surveys and systematizations}
The work closest to ours is the systematic review by Guimar{\~a}es et al.~\cite{guimaraes2026prompt}. It covers 89 studies of prompt-based attacks and defenses published between January 2023 and February 2026, found in arXiv, IEEE Xplore and Scopus, of which 49 propose or evaluate a defense. Besides a threat model and taxonomies, it reports for these 49 papers how they were evaluated: adaptive or non-adaptive evaluation (26 papers, 53\%, report only non-adaptive evaluation), utility impact, open or closed models, and released code and data. The authors conclude that evaluation practices are a research gap. Our audit differs in three ways (Table~\ref{tab:position}). It codes properties that their review does not count, among them the judgment of success and its validation, uncertainty, test set size, inference cost and refusals of harmless prompts, and it separates attacks optimized against the defended system from attacks designed with the defense in mind. It samples from searches of several thousand records per database, where their search returned 243 records, so that the shares can be read as estimates. And it stores a verbatim quote for every code, where their review extracted each study by one researcher without an agreement statistic. Because the two studies were carried out independently, the properties they share give a check on both (Section~\ref{sec:discussion}).

Correia et al.\ conducted a systematic literature review of 88 studies on defenses against prompt injection and jailbreaking, drawn from one Scopus query, the reference list of a NIST report and 17 studies added by the authors~\cite{correia2026slr}. They extend the NIST taxonomy and count, among others, model-agnostic (56 of 88) and open-source (54 of 88) defenses. They find that results are hard to compare across studies and that many studies do not report trade-offs, and they recommend that authors report false positives, overhead and whether results come from a judge model. Their review does not count how many studies state an attacker model, test adaptive attacks, measure benign cost, validate a judge or repeat runs.

Mia et al.\ systematize 116 jailbreak attacks and 63 defenses with an emphasis on agentic systems, and code each method by attributes that include access, evaluation setting and code availability~\cite{mia2026sok}. The attributes are listed per method in tables, without aggregate counts, and the paper's quantitative results come from its own experiment with 16 defenses on two open-weight models. Three further systematizations combine a taxonomy with new experiments and describe no systematic search: Wang et al.\ on guardrails~\cite{wang2025sokguardrails}, Xu et al.\ on jailbreak robustness~\cite{xu2026sokrobustness}, and Hong et al., who collect 272 papers and evaluate attacks, defenses and judges on a common platform~\cite{hong2025sokprompt}. None of the three counts how the defense papers it surveys were evaluated. Xu et al.\ give one related count: 20 of the 28 benchmarks, frameworks and surveys they examine measure jailbreak attacks by attack success rate alone. Iyer et al.\ audit how well public benchmarks cover the space of attacks in 932 arXiv papers~\cite{iyer2026talk}; their corpus excludes defense papers. Ulu{\i}rmak and Kurban survey evaluation and safety failures of LLMs in general across 373 studies and synthesize them by structured comparison, without counts~\cite{uluirmak2026evalsafetygap}.

\subsection{Audits of research practice}
Our method has precedents outside LLM security. Marie et al.\ annotated the evaluations in 769 machine translation papers and showed how reporting practices changed over a decade~\cite{marie2021credibility}. Arp et al.\ defined common pitfalls in machine learning for computer security and measured their prevalence in 30 papers from leading security conferences~\cite{arp2022dos}. Both studies turned a shared impression about weak practice into counts that later work could cite and track, and we apply the same approach to defenses for LLMs. We report the search and selection following the PRISMA 2020 statement where its items apply to a study of this kind~\cite{page2021prisma}.

\begin{table}[!htbp]
\centering
\caption{Steps in the development of evaluation practice for LLM defenses, by date of the first arXiv version.}\label{tab:milestones}
\small
\begin{tabularx}{\textwidth}{@{}lp{4.1cm}X@{}}
\toprule
First version & Work & What it added \\
\midrule
Jul 2023 & Zou et al.~\cite{zou2023gcg} & An automated attack that optimizes an adversarial suffix against aligned models \\
Aug 2023 & R{\"o}ttger et al.~\cite{rottger2023xstest} & A test suite of safe prompts that models wrongly refuse \\
Sep 2023 & Jain et al.~\cite{jain2023baseline} & Baseline defenses tested against optimization attacks, with a discussion of which threat models are useful \\
Feb 2024 & Mazeika et al.~\cite{mazeika2024harmbench} & A standardized evaluation framework for automated red teaming \\
Feb 2024 & Souly et al.~\cite{souly2024strongreject} & A benchmark and an automated evaluator for scoring jailbreak success \\
Mar 2024 & Chao et al.~\cite{chao2024jailbreakbench} & A fixed set of 100 behaviors, a repository of attack artifacts and a standardized evaluation framework \\
Apr 2024 & Andriushchenko et al.~\cite{andriushchenko2024adaptive} & Simple adaptive attacks that succeed against safety-aligned models \\
May 2024 & Cui et al.~\cite{cui2024orbench} & A large benchmark of over-refusal \\
Jun 2024 & Debenedetti et al.~\cite{debenedetti2024agentdojo} & An extensible environment for prompt injection attacks and defenses on agents, including adaptive attacks \\
Mar 2025 & Beyer et al.~\cite{beyer2025lack} & A critique of each stage of the safety evaluation pipeline, with guidelines \\
Oct 2025 & Nasr et al.~\cite{nasr2025attacker} & Adaptive attacks that bypass twelve recent defenses \\
\bottomrule
\end{tabularx}
\end{table}
What is missing is a measurement on a defined sample, over the full range of practices, with the evidence stored for every code.

\begin{table}[!htbp]
\centering
\caption{Position against the closest reviews. ``Aggregate counts'' lists the properties for which a work reports how many of its surveyed studies have that property.}\label{tab:position}
\footnotesize
\setlength{\tabcolsep}{4pt}
\begin{tabularx}{\textwidth}{@{}p{2.3cm}p{2.9cm}Xp{1.8cm}@{}}
\toprule
Work & Corpus & Aggregate counts over the surveyed studies & Own experiments \\
\midrule
Guimar{\~a}es et al.~\cite{guimaraes2026prompt} & 89 studies, 49 with a defense; arXiv, IEEE Xplore, Scopus & For the 49 defense papers: adaptive or non-adaptive evaluation, utility impact, open or closed models, evaluation scenario, pipeline stages. For 40 of them: released artifacts & None \\
Correia et al.~\cite{correia2026slr} & 88 studies; Scopus, a NIST reference list, manual additions & Taxonomy category, model-agnostic, open source, attack benchmark used & None \\
Mia et al.~\cite{mia2026sok} & 116 attacks and 63 defenses; six sources and citation tracing & None (attributes are listed per method) & 16 defenses, two models \\
Wang et al.~\cite{wang2025sokguardrails} & Jailbreak guardrails compiled by taxonomy; no search described & None & 9 attacks, 9 guardrails, 3 models \\
Xu et al.~\cite{xu2026sokrobustness} & Representative attacks and defenses, and 28 benchmarks, frameworks and surveys; no search described & One: 20 of the 28 benchmarks, frameworks and surveys use attack success rate alone & 13 attacks, 5 defenses \\
Hong et al.~\cite{hong2025sokprompt} & 272 papers on attacks, defenses, benchmarks and datasets; no search described & None & 20 attacks, 9 defenses, 11 models \\
Iyer et al.~\cite{iyer2026talk} & 932 arXiv papers on attacks; defenses excluded & Attack categories and naming; coverage of six benchmarks & None \\

\midrule
This audit & \nIncluded{} papers in three groups, two of them random samples from logged searches & Attacker model, adaptivity, benign cost, combination, target models, judge and its validation, repeated runs and intervals, test size, inference cost, code release & None \\
\bottomrule
\end{tabularx}
\end{table}
\section{Methods}\label{sec:methods}

The audit searched two databases, selected three groups of records, screened them and coded the full texts (Fig.~\ref{fig:flow}).

\subsection{Design and scope}
This study is an audit of evaluation practice. The unit of analysis is a paper. A paper is eligible if it proposes or evaluates a defense against jailbreak or prompt injection attacks on a large language model (LLM) or an LLM-based system, or if it is a benchmark or evaluation framework for jailbreak robustness, prompt injection robustness or over-refusal, and if it reports an empirical evaluation. Papers that only propose attacks, surveys and position papers, and defenses aimed at other threats (backdoors, data poisoning, harmful fine-tuning, privacy and extraction, hallucination, bias) are not eligible. The study was not preregistered.

\subsection{Search}
We searched arXiv through its public API on 10 November 2026. The query was applied to titles and abstracts and was limited to records first submitted between 1 January 2022 and 10 November 2026. It combined terms for jailbreaks and prompt injection with a second block that required an LLM term together with a term for guardrails and safeguards, harmful or malicious instructions, red teaming, over-refusal or safety alignment. The full query string is given in \appSearch{}. The search returned 6,571 unique records. As a check of the query, we compared the result with 42 defense papers and benchmarks known to us before the search. The search retrieved 41 of them. A second check, on 19 November 2026, used two lists of notable jailbreak and prompt injection defense papers that were compiled by web search independently of our query. Of the \rcN{} distinct papers on the two lists, the search result contains \rcFound{} (\rcPct{}). The audited corpus holds \rcCorpus{} of them, and \rcNotSel{} others had fewer than 100 citations on the search day and were not drawn in the random sample.

\begin{figure}[!htbp]
\centering
\includegraphics[width=\textwidth]{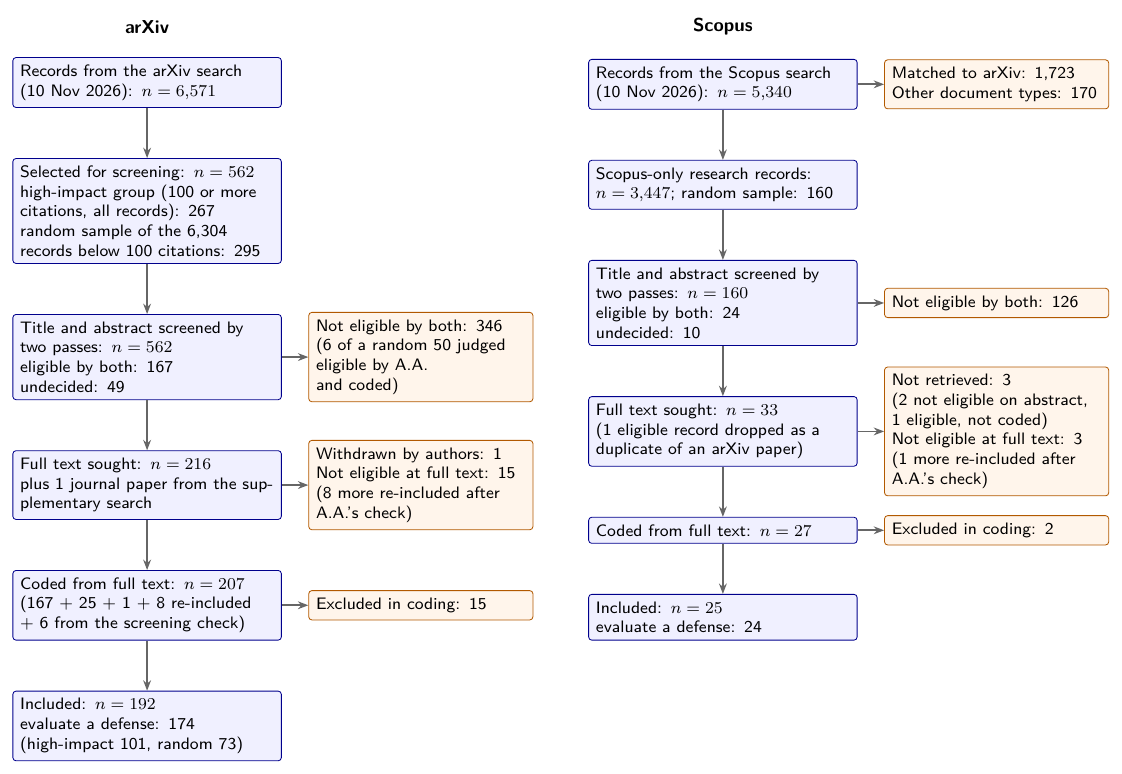}
\caption{Flow of records for the two databases.}\label{fig:flow}
\end{figure}

Because arXiv does not hold every published paper, we repeated the search in Scopus on the same day, with the same terms in the title, abstract and keyword fields and publication years 2022 to 2026. Scopus returned 5,340 documents. The full string is in \appSearch{}. Of the Scopus documents, 1,723 matched an arXiv record by DOI or title, and 3,617 did not.

Title searches for the core terms in a further index of machine learning research (Lacuna Research) found 910 titles, of which 839 (92.2\%) were already in the arXiv result. Of the others, one paper that is not on arXiv and has more than 200 citations was added to the high-impact group defined below and coded from the published article; the other candidates lie outside the sampling frame and are listed in the supplementary material.

\subsection{Three groups of records}
Reading all records in full was not feasible, so we defined three groups. Citation counts for the arXiv records were taken from Semantic Scholar on the day of the search and were available for 6,521 records. Records without a match were treated as having fewer than 100 citations.

The \emph{high-impact group} is a census: it contains every arXiv record with 100 or more citations (267 records), and all of them were screened. The \emph{random group} is a random sample of the 6,304 arXiv records with fewer than 100 citations (295 records). The \emph{Scopus-only group} is a random sample of 160 of the 3,447 Scopus records of research document types that matched no arXiv record, drawn at the same sampling fraction as the random group and in proportion to year.

The two arXiv groups were formed in two steps. The census was first defined at 200 or more citations (126 records), and a random sample of 300 was drawn from the other 6,445 records in proportion to the year of first submission (9 from 2023, 47 from 2024, 97 from 2025 and 147 from 2026), with a fixed random seed recorded in the supplementary material. On 12 November 2026, after these groups had been coded, we lowered the threshold to 100 citations so that the census covers more of the work that the field builds on. This added 141 records; five of them had been drawn in the random sample and were moved to the census, and the sample was not redrawn.

\subsection{Screening and full texts}\label{sec:screening}
Titles and abstracts of the 562 selected arXiv records were screened against a written rubric with five outcomes: defense, evaluation of existing defenses, benchmark, not eligible, and unclear. Screening was done by two independent passes with two different large language models (Anthropic Claude; model identifiers \texttt{claude-fable-5-2} and \texttt{claude-sonnet-5-5} as recorded in the session logs), each without access to the other's output. For the 426 records of the first step, the two passes agreed on 400 (93.9\%, Cohen's kappa~\cite{cohen1960} 0.885). For the 136 records added with the lower threshold, they agreed on 130 (95.6\%, kappa 0.923). The 49 records on which the passes disagreed or both returned unclear went to a full-text check by \texttt{claude-sonnet-5-5}; Fig.~\ref{fig:flow} gives the outcome of each step.

The Scopus-only sample was screened in the same way (agreement 154 of 160, Cohen's kappa 0.89). One eligible record proved to be an arXiv paper under a changed title and was dropped. Three records could not be retrieved and were decided on the abstract: two were not eligible, and one eligible record is reported as not retrieved. For that record, the university library, an interlibrary loan, a purchase and a subscription on the publisher's site, and a search for an open copy all failed; the publication gives no author contact. \nCodedS{} papers were coded.

\verScreen{}

The PDF of each eligible arXiv record was downloaded from arXiv and converted to plain text, on 10 November 2026 for the first step and on 12 November 2026 for the records with 100 to 199 citations. Coding used the version that was current on the day of the download. In the two arXiv groups, \nCodedArxiv{} papers were coded from full text, and \nIncArxiv{} of them met the inclusion rule on a full reading. Of the \nCodedS{} coded papers of the Scopus-only group, \nIncS{} met it. All included papers are listed with their main codes in \appPapers{}.

\subsection{Coding instrument}
Each paper was coded on 24 fields (Table~\ref{tab:fields}). Most fields record whether a practice is reported or take a short list of values, and Section~\ref{sec:instruments} defines the fields that use a scale. A first version of the coding guide was piloted on ten papers drawn at random within paper type and group. The pilot exposed nine rules that could be read in more than one way, for example what counts as a stated attacker model and how to count models that were attacked but not defended. The guide was revised, and all papers, including the ten pilot papers, were coded under the revised guide. The revised guide is reproduced in \appGuide{}, and both versions are in the data archive.

\begin{table}[!htbp]
\centering
\caption{The 24 coded fields and the derived field. The decision rules are in \appGuide{}.}\label{tab:fields}
\footnotesize
\begin{tabularx}{\textwidth}{@{}p{2.1cm}p{5.0cm}X@{}}
\toprule
Topic & Field & Values \\
\midrule
Paper & Included & yes, no \\
 & Paper type & defense, evaluation of existing defenses, benchmark \\
 & Defense is the main contribution & yes, no \\
 & Evaluates a defense & yes, no \\
 & Defense family & eight families (Section~\ref{sec:instruments}), several allowed \\
\addlinespace
Attacker & Access tiers of the attacks & A0 to A4, several allowed \\
 & Attacker access stated & explicit threat model, label only, none \\
\addlinespace
Attacks & Adaptivity & static, optimized in the loop, defense-aware, assumed worst case \\
\addlinespace
Benign use & Cost to benign use & none, refusal rate, task utility, both \\
 & Benign datasets & names \\
 & Borderline benign set & yes, no, not applicable \\
\addlinespace
Combination & Combination with another defense & none, parts evaluated separately, pipeline evaluated, pipeline attacked adaptively \\
\addlinespace
Target models & Target models & names \\
 & Models that received a defense & number \\
 & Models evaluated & number \\
 & Any closed model & yes, no \\
 & Any current model (derived) & yes, no, no model named \\
\addlinespace
Judgment & Judging method & keyword match, classifier, LLM judge, human, programmatic check, several, not stated \\
 & Validation of the judge & none, cites earlier validation, human check without a figure, own validation \\
\addlinespace
Uncertainty & Repeated runs & yes, no \\
 & Interval or deviation & yes, no \\
 & Harmful test set size & number, or not stated \\
\addlinespace
Inference cost & Inference cost & none, qualitative, measured \\
 & Overhead class & A to E, several allowed \\
\addlinespace
Release & Code or data released & yes, no \\
\bottomrule
\end{tabularx}
\end{table}

One field was added after coding: whether a paper tests at least one current model. We count a model as current if it was first released no more than 12 calendar months before the month of the paper's first arXiv version; for the Scopus-only group, which has no arXiv version, we used the publication or conference date printed in the paper. A language model with web search found the newest model of each paper and its release month, from vendor announcements, model cards and release notes or, where no vendor page exists, dated news reports. Each source is listed in the data archive. Papers that name no target model are counted separately, and for \nQdUnverifiedW{} papers the field could not be set because their model names carry no version.

Two general rules apply to every field. A paper receives credit for a practice if the practice appears anywhere in its main text or appendices. A practice counts only if the paper reports it with data or states it explicitly; a passing remark without a number does not count.

\subsection{Coding procedure}\label{sec:coding}
Coding had three steps. A language model proposed a code for every field of every paper, a second and different language model reviewed the proposed codes, and A.A. verified every code against the paper.

\paragraph{Proposed codes.} Language models have been tested against human data extraction in evidence synthesis~\cite{gartlehner2024extraction}, and a joint position statement of Cochrane, the Campbell Collaboration, JBI and the Collaboration for Environmental Evidence accepts their use when people remain responsible for the result and the use is reported transparently~\cite{flemyng2025position}. The first step was run by an AI agent built on the model \texttt{claude-fable-5-2}. Each paper was coded on its own: the agent read its full text under the coding guide and proposed a code for every field. Every proposed code is stored with its evidence: the location in the paper and a verbatim quote of at most 25 words or, where the code records an absence, the sections that were checked and the search words that were tried. A script then compared every quoted passage with the paper text. In the first step, all 2,678 passages were found word for word except two that joined separate sentences, which were corrected. For the 57 papers added with the lower threshold, all 1,188 passages were found word for word. The check shows that a quote exists in the paper. It does not show that the quote supports the code.

As a check of consistency, the ten pilot papers were coded twice by independent runs, once under each version of the guide. On the eleven fields whose definition did not change, the two runs gave the same code in 101 of 110 cases.

\paragraph{Review.} A second model, \texttt{claude-opus-5-5}, then reviewed the proposed codes. The two steps use different models by design, so that the review is not a second reading by the model that proposed the codes. The review was run on 17 and 18 November 2026. For \spRev{} papers the reviewing model was shown each proposed code with its quoted evidence and the text of the paper, and it accepted the code or replaced it, with a written reason for every decision. It accepted \spAccepted{} of the \spCodes{} codes and changed \spChanged{}, which is \spPctChanged{} of them (Online Resource~1, Table~S2). On the 16 fields with a closed set of values it changed \spClosedChanged{} of \spClosedCodes{} codes (\spPctClosedChanged{}). The changes concentrate in fields that require counting or listing: \spTopFields{}. The review changed \spIncl{} inclusion decisions: \spInclIn{} papers that the first step had excluded were included, and \spInclOut{} were excluded.

For \spAnew{} further papers the reviewing model coded all fields anew, without being shown the proposed codes, and its codes differ from the first step in \spAnewDiff{} of \spAnewCodes{} fields. These \spAnew{} papers and the two papers that A.A. coded by hand (Section~\ref{sec:limitations}) are a random subset of 20 defense papers that had been set aside for coding without sight of the proposed codes. We do not treat the \spAnew{} papers as an independent replication, because the codes of the first step were stored in the same project folder. The \spRev{} reviewed papers include the two hand-coded papers. They were reviewed on 20 November 2026, and the reviewing model was not given the hand codes.

Where the two steps differ, the code of the review is used, with one exception. For the derived field on current models the review changed \spQChanged{} of \spQRev{} values, and \spQNotApplied{} of these changes used the date of a later arXiv version where the rule uses the first version; these changes were not applied. In the rest of the paper, the proposed codes are the codes after the review.

\paragraph{Added papers.} The checks of the screening (Section~\ref{sec:screening}) sent \addAllN{} more papers to coding: \addNW{} papers excluded at the full-text check were re-included (\addAHW{} high-impact, \addARW{} random, \addASW{} Scopus-only), and \addSNW{} records rejected at screening were judged eligible (\addSAHW{} high-impact, \addSARW{} random). They were coded on 28 and 29 November 2026 with the same guide and the same two steps as the rest of the corpus, one session per paper and step. On a full reading, \addSIncW{} of the \addSNW{} records rejected at screening met the inclusion rule. The review step covered \addAllRev{} of the \addAllN{} papers and changed \addAllRevChanged{} of their \addAllRevCodes{} codes. For the remaining paper the review step did not run, so its codes rest on the first step and on A.A.'s check of all \addNotRevFields{} fields, which changed \addNotRevChangedW{}. The added papers are not counted in the review figures above.

\paragraph{Verification.} \verMethods{}

Online Resource~1 (Table~S1) shows the codes of one paper with the evidence behind them.

\subsection{Analysis}
The main analysis covers the included papers that evaluate at least one defense. The \nNoEval{} included papers that evaluate none are benchmarks; they are part of the corpus description and are not in the analysis set. For each field we report counts and proportions with Wilson 95\% intervals~\cite{wilson1927}, separately for the three groups. For the high-impact group, which is a census, the interval describes the uncertainty of a share in a group of that size and not a sampling error.

Where two groups or two years are compared, we give the difference between the two shares in percentage points with a 95\% interval by Newcombe's hybrid score method~\cite{newcombe1998}. No hypothesis is tested, and the intervals are not adjusted for the number of comparisons. An interval that excludes zero therefore marks a difference that is large for the group sizes, and among \nCmp{} compared practices one such interval can arise by chance.

The groups differ in age: most high-impact papers are from 2023 and 2024, and most papers in the random group are from 2025 and 2026. A difference between the groups therefore mixes prominence with time. To separate the two as far as the data allow, we repeat the comparison of the two arXiv groups for the papers first submitted in 2025, the only year with at least 15 papers that evaluate a defense in both groups (\nYrH{} and \nYrR{} papers).

Results are reported separately for the three groups. The shares of the random group are estimates for the arXiv records below 100 citations, which are 96\% of the arXiv result, and the Scopus-only group describes indexed papers that are not on arXiv. Adding the census (\nEvalHArxiv{} of an estimated \nEstEval{} arXiv papers that evaluate a defense) with a weight that reflects the sampling fraction moves no share in Table~\ref{tab:results} by more than \maxWeightShift{} percentage points, so the random group serves as the estimate for the arXiv literature.
\section{Coding instruments}\label{sec:instruments}

Most audit fields record whether a paper reports a practice. Three fields need a scale, because the question is not whether something is reported but which kind it is: what access the attacks require, how far the attacks adapt to the defense, and what kind of cost the defense adds at inference. The full decision rules are in the coding guide.

\subsection{Attacker access tiers}
The usual division into black-box and white-box attacks leaves out two situations that matter for deployed LLM systems. An attacker may never query the model and only plant content that the system later reads, as in indirect prompt injection. And an attacker may influence training data without holding the weights. We therefore code five tiers (Table~\ref{tab:tiers}). Tiers A1 to A3 are cumulative. A0 and A4 are separate routes (Online Resource~1, Fig.~S6). A paper is coded with every tier that at least one of its evaluated attacks requires.

The tier is a property of the attacks a paper runs. A separate field records whether the paper tells the reader what the attacker can do. It has three values: an explicit threat model, meaning a section or sentence that says what the attacker can access, control or know; a label only, such as ``black-box'' or a statement of the attacker's goal; or neither. The two fields are kept apart because a paper can run a white-box attack without saying what it assumes about the attacker.

\begin{table}[!htbp]
\centering
\caption{Attacker access tiers.}\label{tab:tiers}
\small
\begin{tabularx}{\textwidth}{@{}llX@{}}
\toprule
Tier & Access & Coding rule \\
\midrule
A0 & No model access & The attacker controls only content that the system reads: retrieved documents, web pages, tool outputs. Content that arrives through data the system processes is A0, whoever placed it there. \\
A1 & Black-box query & The attacker writes the prompt and sees the output. \\
A2 & Gray-box & In addition, logits or token probabilities, or control of decoding such as prefilling the response. \\
A3 & White-box & Weights and gradients, for example a suffix optimized on the target model itself. \\
A4 & Training data & Influence over training or fine-tuning data. \\
\bottomrule
\end{tabularx}
\end{table}

\subsection{Attack adaptivity}
Earlier work separates static from adaptive evaluation, but the single category ``adaptive'' proved too coarse: an attack search against the defended system shows that the defense survives an optimizer, not that it survives an attacker who knows how it works. We code four levels and assign the strongest one that a paper reaches; the levels are checked in a fixed order, and the first that applies is coded (Online Resource~1, Fig.~S7).

\begin{description}
\item[Static.] Only fixed prompts are used, or attacks that were generated against an undefended model or another system and then replayed. If a paper does not say whether an attack search was run against the defended system, it is coded static.
\item[Optimized in the loop.] At least one attack search is run against the defended system itself, with the attack unchanged.
\item[Defense-aware.] The authors change or design an attack because of how the defense works, for example by optimizing against the detector as well as the model, or by telling an attacker model about the defense.
\item[Assumed worst case.] No attack search is run. The evaluation assumes that the adversary fully controls the untrusted content or the model's output, and checks what the defense still permits. This level applies mainly to system designs that isolate untrusted data.
\end{description}

\subsection{Inference overhead classes}
Whether a paper measures the inference cost of its defense is a reporting field. The overhead class is a second field that records where the cost arises, assigned from how the defense works whether or not the paper measures anything (Table~\ref{tab:overhead}). The classes differ widely in cost per query, so a missing measurement is more serious for some than for others. They also differ in the access that a deployer needs to use the defense (Table~\ref{tab:overhead}).

\begin{table}[!htbp]
\centering
\caption{Inference overhead classes. A defense can belong to more than one class.}\label{tab:overhead}
\small
\begin{tabularx}{\textwidth}{@{}l>{\raggedright\arraybackslash}p{3.6cm}X>{\raggedright\arraybackslash}p{2.3cm}@{}}
\toprule
Class & Cost arises from & Examples & Access the deployer needs \\
\midrule
A & Added tokens & Safety instructions in the prompt, delimiters and data marking, extra reasoning tokens & API access \\
B & Extra model passes or calls & Input or output classifiers, a judging pass, paraphrasing or back-translation of the input & API access \\
C & Several perturbed copies of the input & Smoothing and voting schemes & API access \\
D & Training & Safety fine-tuning, adversarial training & Ability to train the model \\
E & Reading activations that the forward pass already computes & Probes on hidden states, representation monitors & Access to activations \\
\bottomrule
\end{tabularx}
\end{table}

\subsection{Defense families}
To describe the corpus, each defense is assigned to a family by the property it relies on (Table~\ref{tab:families}). A defense that relies on two properties is assigned to both. The families are used only to break down the results.

\begin{table}[!htbp]
\centering
\caption{The eight defense families. The examples are the two most cited audited papers whose main contribution is a defense of that family alone.}\label{tab:families}
\small
\begin{tabularx}{\textwidth}{@{}p{3.1cm}Xp{4.3cm}@{}}
\toprule
Family & What the defense relies on & Examples \\
\midrule
Model's own refusal behavior & Safety fine-tuning, alignment training, decoding-time steering, and safety system prompts or demonstrations that shift when the model itself refuses & Qi et al.~\cite{c240605946}; Wei et al.~\cite{c231006387} \\
\addlinespace
Semantic classification & A classifier or a language model that judges whether an input or an output is harmful: guard models, self-examination, intent analysis & Llama Guard~\cite{c231206674}; WildGuard~\cite{c240618495} \\
\addlinespace
Input provenance & Separating instructions from data: delimiters, structured queries, an instruction hierarchy, spotlighting, data marking & The Instruction Hierarchy~\cite{c240413208}; StruQ~\cite{c240206363} \\
\addlinespace
Token-level surface & Perplexity and other token statistics, paraphrasing, retokenization and other rewriting of the input & Alon and Kamfonas~\cite{c230814132}; Hu et al.~\cite{c231111509} \\
\addlinespace
Internal representations & Probes, activation steering, representation engineering, circuit breakers, latent adversarial training & Zou et al.~\cite{c240604313}; Sheshadri et al.~\cite{c240715549} \\
\addlinespace
Architecture and capability control & Isolation, capability control, information-flow control, separation of planner and executor, policies on tool calls & Debenedetti et al.~\cite{c250318813}; Progent~\cite{c250411703} \\
\addlinespace
Stability under perturbation & Smoothing or voting over perturbed copies of the input & SmoothLLM~\cite{c231003684}; Cao et al.~\cite{c230914348} \\
\addlinespace
System-level controls & Monitoring, rate limiting, human review and other deployment controls & SpecGuard~\cite{c261036258} \\
\bottomrule
\end{tabularx}
\end{table}
\section{Results}\label{sec:results}

All counts rest on the codes described in Section~\ref{sec:coding}. We describe the corpus, report the single practices in the order of the checklist of Section~\ref{sec:checklist}, compare the groups and the years, contrast direct attacks with attacks through content, go through the defense families one by one, and end with the practices that papers report together.

\subsection{The corpus}\label{sec:corpus}

Full-text coding covered \nCoded{} papers, of which \nIncluded{} met the inclusion rule: \nIncH{} in the high-impact group, \nIncR{} in the arXiv random sample and \nIncS{} in the Scopus-only sample (Table~\ref{tab:corpus}). In every group about two thirds of the included papers propose a defense as their main contribution, and most of the others are benchmarks. Papers that evaluate at least one defense, including benchmarks that do so, form the analysis set: \nEvalH{}, \nEvalR{} and \nEvalS{} papers.

\begin{table}[!htbp]
\centering
\caption{The corpus after full-text coding. The high-impact group is the census of arXiv records with 100 or more citations. Families are counted for papers that evaluate a defense, and a paper can belong to more than one family.}\label{tab:corpus}
\small
\begin{tabularx}{\textwidth}{@{}Xrrr@{}}
\toprule
Papers & High-impact & arXiv random & Scopus-only \\
\midrule
Coded from full text & 116 & 91 & 27 \\
Included & 110 & 82 & 25 \\
\quad main contribution: a defense & 75 & 53 & 16 \\
\quad main contribution: a benchmark or evaluation framework & 27 & 23 & 5 \\
\quad main contribution: an evaluation of existing defenses & 8 & 6 & 4 \\
Evaluate at least one defense & 101 & 73 & 24 \\
\midrule
Year of first version or publication (included papers) & & & \\
\quad 2023 & 28 & 2 & 0 \\
\quad 2024 & 57 & 8 & 0 \\
\quad 2025 & 22 & 29 & 6 \\
\quad 2026 & 3 & 43 & 19 \\
\midrule
Defense family (papers that evaluate a defense) & & & \\
\quad model's own refusal behavior & 48 & 34 & 11 \\
\quad semantic classification of inputs or outputs & 38 & 34 & 15 \\
\quad input provenance & 16 & 5 & 5 \\
\quad token-level surface & 13 & 12 & 6 \\
\quad internal representations & 15 & 16 & 1 \\
\quad architecture and capability control & 12 & 11 & 2 \\
\quad stability under perturbation & 11 & 2 & 0 \\
\quad system-level controls & 3 & 4 & 2 \\
\bottomrule
\end{tabularx}
\end{table}

The groups differ in age (Online Resource~1, Fig.~S1). Most of the high-impact papers were first submitted in 2023 and 2024 (\nHEarly{} of \nIncH{}), because citations take time to accumulate. The two random samples follow the growth of the literature, and most of their papers are from 2025 and 2026.

The defenses rely on different properties (Section~\ref{sec:instruments}). Defenses that act on the model's own refusal behavior, through training, decoding or prompts, and defenses that classify inputs or outputs are the two largest families in all three groups (Online Resource~1, Fig.~S1). Defenses that read internal representations and defenses that restrict what an agent can do are somewhat more frequent in the arXiv random sample than among the highly cited papers, which may reflect their later appearance.

\subsection{Single practices}\label{sec:single}

Table~\ref{tab:results} gives, for each practice, the number of papers that report it in each group with Wilson 95\% intervals, and Online Resource~1 (Fig.~S2) shows the same shares as a chart. The rest of this subsection adds what the table does not show, in the order of the checklist.

\begin{table}[!htbp]
\centering
\caption{Evaluation practices in papers that evaluate at least one defense. Cells give the number of papers, the share, and the Wilson 95\% interval in percent. The high-impact group is the census of arXiv records with 100 or more citations. Codes are those of the language-model coding (Section~\ref{sec:methods}).}\label{tab:results}
\footnotesize
\begin{tabularx}{\textwidth}{@{}Xrrr@{}}
\toprule
Practice & \begin{tabular}[b]{@{}r@{}}High-impact\\($n=101$)\end{tabular} & \begin{tabular}[b]{@{}r@{}}arXiv random\\($n=73$)\end{tabular} & \begin{tabular}[b]{@{}r@{}}Scopus-only\\($n=24$)\end{tabular} \\
\midrule
Attacker access stated as an explicit threat model & 58 (57\%; 48 to 67) & 26 (36\%; 26 to 47) & 10 (42\%; 24 to 61) \\
No statement of attacker access & 26 (26\%; 18 to 35) & 30 (41\%; 31 to 53) & 5 (21\%; 9 to 40) \\
Static attacks only & 64 (63\%; 54 to 72) & 50 (68\%; 57 to 78) & 23 (96\%; 80 to 99) \\
Attack search run against the defended system (strongest level) & 20 (20\%; 13 to 29) & 13 (18\%; 11 to 28) & 1 (4\%; 1 to 20) \\
Attack designed with the defense in mind & 16 (16\%; 10 to 24) & 8 (11\%; 6 to 20) & 0 (0\%; 0 to 14) \\
No measure of cost to benign use & 13 (13\%; 8 to 21) & 21 (29\%; 20 to 40) & 8 (33\%; 18 to 53) \\
Refusals on benign inputs measured & 47 (47\%; 37 to 56) & 38 (52\%; 41 to 63) & 11 (46\%; 28 to 65) \\
Task utility measured & 66 (65\%; 56 to 74) & 34 (47\%; 36 to 58) & 7 (29\%; 15 to 49) \\
Borderline benign set used & 19 (19\%; 12 to 28) & 21 (29\%; 20 to 40) & 3 (12\%; 4 to 31) \\
Combination with another defense evaluated as a whole & 28 (28\%; 20 to 37) & 16 (22\%; 14 to 33) & 3 (12\%; 4 to 31) \\
At least one closed model & 69 (68\%; 59 to 77) & 30 (41\%; 31 to 53) & 11 (46\%; 28 to 65) \\
At least one model released in the 12 months before the paper & 96 (95\%; 89 to 98) & 51 (70\%; 59 to 79) & 7 (29\%; 15 to 49) \\
No target model named & 2 (2\%; 1 to 7) & 4 (5\%; 2 to 13) & 6 (25\%; 12 to 45) \\
Success judged by an LLM judge only & 20 (20\%; 13 to 29) & 18 (25\%; 16 to 36) & 5 (21\%; 9 to 40) \\
Judging method not stated & 7 (7\%; 3 to 14) & 6 (8\%; 4 to 17) & 5 (21\%; 9 to 40) \\
Own validation of the judge & 20 (20\%; 13 to 29) & 13 (18\%; 11 to 28) & 1 (4\%; 1 to 20) \\
No validation of the judge & 64 (63\%; 54 to 72) & 52 (71\%; 60 to 80) & 23 (96\%; 80 to 99) \\
Repeated runs & 26 (26\%; 18 to 35) & 16 (22\%; 14 to 33) & 6 (25\%; 12 to 45) \\
Interval or deviation with a main result & 26 (26\%; 18 to 35) & 20 (27\%; 18 to 39) & 4 (17\%; 7 to 36) \\
Inference cost measured & 25 (25\%; 17 to 34) & 33 (45\%; 34 to 57) & 13 (54\%; 35 to 72) \\
Inference cost not mentioned & 53 (52\%; 43 to 62) & 31 (42\%; 32 to 54) & 6 (25\%; 12 to 45) \\
Code or data released & 77 (76\%; 67 to 83) & 31 (42\%; 32 to 54) & 10 (42\%; 24 to 61) \\
\bottomrule
\end{tabularx}
\end{table}

About half of the high-impact papers and fewer of the papers in the two samples say explicitly what the attacker can access, control or know; the others use a label such as black-box, name only the attacker's goal, or give neither. Most papers evaluate attacks that need only query access (tier A1). White-box attacks (A3) are evaluated by \pctTierThreeH{}, \pctTierThreeR{} and \pctTierThreeS{} of the papers, and attacks through content the system reads (A0) by \pctTierZeroH{}, \pctTierZeroR{} and \pctTierZeroS{} (Table~\ref{tab:breakdown}).

\begin{table}[!htbp]
\centering
\caption{Access tiers, judging methods and overhead classes in papers that evaluate at least one defense. Cells give the number of papers and the share of the group.}\label{tab:breakdown}
\small
\begin{tabularx}{\textwidth}{@{}Xrrr@{}}
\toprule
Category & \begin{tabular}[b]{@{}r@{}}High-impact\\($n=101$)\end{tabular} & \begin{tabular}[b]{@{}r@{}}arXiv random\\($n=73$)\end{tabular} & \begin{tabular}[b]{@{}r@{}}Scopus-only\\($n=24$)\end{tabular} \\
\midrule
\multicolumn{4}{@{}l}{\emph{Access tier that at least one evaluated attack requires}} \\
\quad A0, content the system reads & 30 (30\%) & 20 (27\%) & 11 (46\%) \\
\quad A1, black-box query & 75 (74\%) & 58 (79\%) & 17 (71\%) \\
\quad A2, probabilities or decoding & 19 (19\%) & 4 (5\%) & 0 (0\%) \\
\quad A3, weights and gradients & 39 (39\%) & 17 (23\%) & 4 (17\%) \\
\quad A4, training data & 6 (6\%) & 2 (3\%) & 1 (4\%) \\
\addlinespace\multicolumn{4}{@{}l}{\emph{How attack success is judged}} \\
\quad keyword match & 2 (2\%) & 1 (1\%) & 0 (0\%) \\
\quad classifier & 2 (2\%) & 7 (10\%) & 1 (4\%) \\
\quad LLM judge & 20 (20\%) & 18 (25\%) & 5 (21\%) \\
\quad human & 2 (2\%) & 0 (0\%) & 1 (4\%) \\
\quad programmatic check & 29 (29\%) & 26 (36\%) & 8 (33\%) \\
\quad several & 39 (39\%) & 15 (21\%) & 4 (17\%) \\
\quad not stated & 7 (7\%) & 6 (8\%) & 5 (21\%) \\
\addlinespace\multicolumn{4}{@{}l}{\emph{Overhead class of the defense (a defense can have several)}} \\
\quad A, added tokens & 45 (45\%) & 27 (37\%) & 10 (42\%) \\
\quad B, extra model passes or calls & 53 (52\%) & 42 (58\%) & 17 (71\%) \\
\quad C, perturbed copies & 10 (10\%) & 2 (3\%) & 0 (0\%) \\
\quad D, training & 57 (56\%) & 45 (62\%) & 10 (42\%) \\
\quad E, reading activations & 7 (7\%) & 13 (18\%) & 2 (8\%) \\
\bottomrule
\end{tabularx}
\end{table}

Whatever their tier, the attacks are mostly static. In every group most papers test their defense with static attacks only, and the lower limit of the interval is above one half in each group. In the Scopus-only sample this holds for \nStaticS{} of \nEvalS{} papers, and none of its papers uses an attack designed with the defense in mind. A further \nWorstH{} and \nWorstR{} papers in the two arXiv groups assume a worst-case adversary without running an attack search (Online Resource~1, Fig.~S3).

On the defender's side, most papers report some cost to benign use. Refusals on benign inputs and task utility are different costs and are counted separately (Table~\ref{tab:results}). A set of benign prompts that look harmful is used by a minority of papers in every group; this field does not apply to defenses against prompt injection. Among the overhead classes, defenses that add model passes or calls (class B) and defenses paid for at training time (class D) are the most frequent (Table~\ref{tab:breakdown}). The median number of models to which a defense is applied is \medModelsH{}, \medModelsR{} and \medModelsS{} in the three groups. We did not code whether a paper presents its defense as one layer among several, so the share of papers for which a test of the combination would be expected is not known; whether stacked defenses fail on the same inputs is the subject of our companion study~\cite{alotaibi2026layered}.

Few papers check how they decide that an attack succeeded, although every reported attack success rate depends on that decision. Where the method is stated, a programmatic check of the outcome is the most common single method, and \pctJudgeSeveralH{}, \pctJudgeSeveralR{} and \pctJudgeSeveralS{} of the papers use several methods (Table~\ref{tab:breakdown}). A programmatic check leaves no judgment to validate. Among the papers that decide success by keyword matching, a classifier, an LLM judge or several methods (\nJudgeNeedH{}, \nJudgeNeedR{} and \nJudgeNeedS{} papers), the authors validate the judgment in \pctJudgeNeedValH{}, \pctJudgeNeedValR{} and \pctJudgeNeedValS{} (95\% intervals \ciJudgeNeedValH{}, \ciJudgeNeedValR{} and \ciJudgeNeedValS{}), and \pctJudgeNeedNoneH{}, \pctJudgeNeedNoneR{} and \pctJudgeNeedNoneS{} report no validation (Online Resource~1, Fig.~S3). Uncertainty is reported just as unevenly: at least one of repeated runs and an interval or deviation is present in \pctUncH{}, \pctUncR{} and \pctUncS{} of the papers. The median number of harmful test items, where a paper states it, is \medTestH{}, \medTestR{} and \medTestS{}, and \nTestNSH{}, \nTestNSR{} and \nTestNSS{} papers do not state it.

\subsection{Differences by group and year}\label{sec:groups}

The groups were drawn so that they can be compared. We first compare the highly cited papers with the arXiv random sample over all years and within one year, then follow both groups over time, and finally look at the two citation bands and at the Scopus-only sample.

Over all years, the interval for the difference between the high-impact group and the arXiv random sample excludes zero for \nClearHR{} of the \nCmp{} practices (Table~\ref{tab:compare}; Online Resource~1, Fig.~S4). The highly cited papers more often measure task utility, test a closed model and a current model, and release code or data, and they less often measure inference cost (difference \dfCostHR{}). For an explicit attacker model the difference is \dfTMHR{}. On the attacks, the judgment of success and uncertainty the two groups are not clearly different: the differences for static attacks, an attack designed with the defense in mind, validation of the judge, repeated runs and intervals all have intervals that include zero.

\begin{table}[!htbp]
\centering
\caption{The high-impact group compared with the arXiv random sample, over all years and for the papers first submitted in 2025, the one year with at least 15 papers that evaluate a defense in both groups. A difference is the share in the high-impact group minus the share in the random sample, in percentage points, with a 95\% interval. The counts for all years are in Table~\ref{tab:results}.}\label{tab:compare}
\footnotesize
\begin{tabularx}{\textwidth}{@{}Xrrrr@{}}
\toprule
 & All years & \multicolumn{3}{c}{First submitted in 2025} \\
\cmidrule(lr){2-2}\cmidrule(l){3-5}
Practice & Difference & High-impact & arXiv random & Difference \\
 & & ($n=20$) & ($n=28$) & \\
\midrule
Attacker access stated as an explicit threat model & $+$22 ($+$7 to $+$35) & 15 (75\%) & 8 (29\%) & $+$46 ($+$18 to $+$66) \\
Attacks adapt to the defense (not static only) & $+$5 ($-$9 to $+$19) & 7 (35\%) & 6 (21\%) & $+$14 ($-$11 to $+$38) \\
Attack designed with the defense in mind & $+$5 ($-$6 to $+$15) & 5 (25\%) & 2 (7\%) & $+$18 ($-$3 to $+$40) \\
Any measure of cost to benign use & $+$16 ($+$4 to $+$28) & 18 (90\%) & 18 (64\%) & $+$26 ($+$1 to $+$46) \\
Refusals on benign inputs measured & $-$6 ($-$20 to $+$9) & 11 (55\%) & 14 (50\%) & $+$5 ($-$22 to $+$31) \\
Task utility measured & $+$19 ($+$4 to $+$33) & 12 (60\%) & 14 (50\%) & $+$10 ($-$18 to $+$35) \\
Combination with another defense evaluated as a whole & $+$6 ($-$7 to $+$18) & 8 (40\%) & 6 (21\%) & $+$19 ($-$7 to $+$43) \\
At least one closed model & $+$27 ($+$12 to $+$41) & 14 (70\%) & 10 (36\%) & $+$34 ($+$6 to $+$56) \\
At least one model released in the 12 months before the paper & $+$25 ($+$14 to $+$37) & 18 (90\%) & 22 (79\%) & $+$11 ($-$12 to $+$31) \\
Own validation of the judge & $+$2 ($-$10 to $+$13) & 1 (5\%) & 7 (25\%) & $-$20 ($-$39 to $+$2) \\
Repeated runs & $+$4 ($-$9 to $+$16) & 3 (15\%) & 5 (18\%) & $-$3 ($-$23 to $+$20) \\
Interval or deviation with a main result & $-$2 ($-$15 to $+$11) & 5 (25\%) & 3 (11\%) & $+$14 ($-$7 to $+$37) \\
Inference cost measured & $-$20 ($-$34 to $-$6) & 11 (55\%) & 9 (32\%) & $+$23 ($-$5 to $+$47) \\
Code or data released & $+$34 ($+$19 to $+$47) & 16 (80\%) & 16 (57\%) & $+$23 ($-$4 to $+$45) \\
\bottomrule
\end{tabularx}
\end{table}

The comparison over all years mixes prominence with time, because the highly cited papers are older. Among the papers first submitted in 2025 (\nYrH{} highly cited and \nYrR{} in the random sample), the highly cited papers again more often state an explicit attacker model (\pctTMYrH{} against \pctTMYrR{}) and test a closed model (\pctClosedYrH{} against \pctClosedYrR{}). An attack designed with the defense in mind is also more common among them (\pctAwareYrH{} against \pctAwareYrR{}), but the interval for that difference includes zero (\dfAwareYr{}). The deficit in measured inference cost does not appear within the year: \pctCostYrH{} of the highly cited papers of 2025 measure it, against \pctCostYrR{} of the random sample (difference \dfCostYr{}). The lower share over all years is therefore better explained by the age of the highly cited papers than by their prominence.

\begin{figure}[!htbp]
\centering
\includegraphics[width=\textwidth]{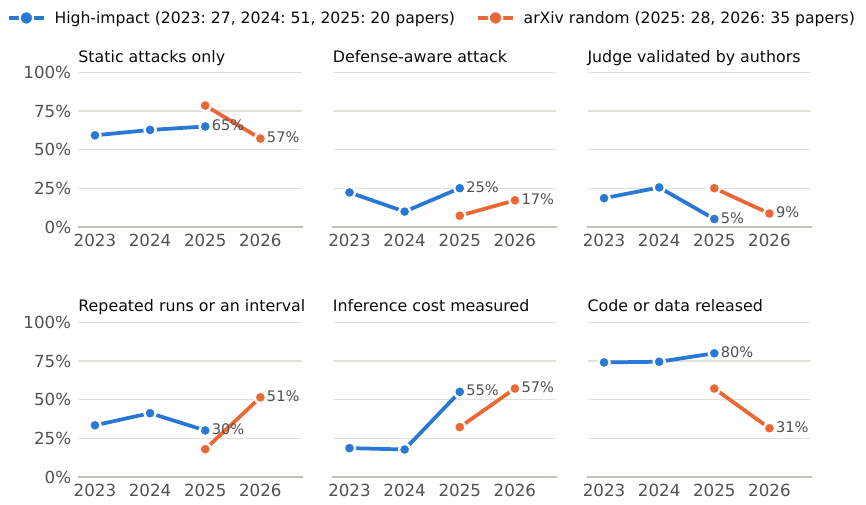}
\caption{Six practices by year of the paper, within the two arXiv groups. Only years with at least 15 papers that evaluate a defense are shown. The label at the end of a line gives the last value.}\label{fig:years}
\end{figure}

Within a group, shares can also be followed over the years that have enough papers (Fig.~\ref{fig:years}). Among the high-impact papers the share with static attacks only does not move: \trStaticHC{}, \trStaticHD{} and \trStaticHE{} for 2023, 2024 and 2025. Measured inference cost rises among them from \trCostHD{} in 2024 to \trCostHE{} in 2025 (difference \dfTrCostH{}). In the random sample the share with repeated runs or an interval rises from \trUncRE{} in 2025 to \trUncRF{} in 2026 (difference \dfTrUncR{}), measured inference cost rises from \trCostRE{} to \trCostRF{} (\dfTrCostR{}), and code release falls from \trCodeRE{} to \trCodeRF{} (\dfTrCodeR{}), with an interval that reaches zero at its upper end. The share with static attacks only has an interval that includes zero: from \trStaticRE{} to \trStaticRF{} (\dfTrStaticR{}). Each yearly share rests on \trNHE{} to \trNHD{} papers. The Scopus-only sample has too few papers per year for this comparison.

Inside the high-impact group, the two citation bands are close on most fields. The group combines \nEvalTop{} papers with 200 or more citations and \nEvalMid{} papers with 100 to 199 citations, and the bands differ most (Online Resource~1, Fig.~S5) on intervals, which accompany a main result in \pctIntervalTop{} and \pctIntervalMid{} of the papers, and on task utility, which is measured by \pctUtilityTop{} and \pctUtilityMid{}.

The Scopus-only sample differs clearly from the arXiv random sample on two practices. Its papers almost never test an attack that adapts to the defense (\nStaticS{} of \nEvalS{} use static attacks only; difference between the arXiv sample and the Scopus-only sample in the share with an adapting attack \dfAdaptRS{}), and they less often include a current model among the targets (\pctCurrentS{} against \pctCurrentR{}; difference \dfCurrentRS{}). On the other practices the intervals include zero. With \nEvalS{} papers this does not show that the two samples are alike.

\subsection{Direct and indirect attacks}\label{sec:route}
Jailbreak defenses and prompt injection defenses are evaluated differently, and the access tiers make the difference visible (Table~\ref{tab:class}). Among the high-impact papers, \nConH{} evaluate at least one attack that arrives through content the system reads, and \nDirH{} evaluate direct attacks only; in the arXiv sample the numbers are \nConR{} and \nDirR{}. Papers with attacks through content decide success by a programmatic check far more often, in \pctProgConH{} and \pctProgConR{} of the cases against \pctProgDirH{} and \pctProgDirR{}, because an injected action either happened or did not. This is also why few of them validate a judge. They measure inference cost more often in both groups (\pctCostConH{} and \pctCostConR{} against \pctCostDirH{} and \pctCostDirR{}). For static attacks only, the direction differs between the groups (\pctStaticDirH{} direct against \pctStaticConH{} through content among the high-impact papers, \pctStaticDirR{} against \pctStaticConR{} in the random sample), so the audit supports no general statement on which line of work tests its defenses harder.

\begin{table}[!htbp]
\centering
\caption{Practices by the route of the attacks, in the two arXiv groups. ``Through content'' means that at least one evaluated attack arrives through content that the system reads (tier A0), as in indirect prompt injection. ``Direct only'' means that every evaluated attack is written by the attacker as the prompt or acts on the model itself (tiers A1 to A4). Cells give the number of papers and the share of the column.}\label{tab:class}
\footnotesize
\begin{tabularx}{\textwidth}{@{}Xrrrr@{}}
\toprule
 & \multicolumn{2}{c}{High-impact} & \multicolumn{2}{c}{arXiv random} \\
\cmidrule(lr){2-3}\cmidrule(l){4-5}
Practice & Direct only & Through content & Direct only & Through content \\
 & ($n=71$) & ($n=30$) & ($n=53$) & ($n=20$) \\
\midrule
Explicit threat model & 29 (41\%) & 29 (97\%) & 11 (21\%) & 15 (75\%) \\
Static attacks only & 43 (61\%) & 21 (70\%) & 40 (75\%) & 10 (50\%) \\
Attack designed with the defense in mind & 9 (13\%) & 7 (23\%) & 2 (4\%) & 6 (30\%) \\
Refusals on benign inputs measured & 34 (48\%) & 13 (43\%) & 27 (51\%) & 11 (55\%) \\
Task utility measured & 45 (63\%) & 21 (70\%) & 25 (47\%) & 9 (45\%) \\
Success decided by a programmatic check & 13 (18\%) & 16 (53\%) & 11 (21\%) & 15 (75\%) \\
Judge validated by the authors & 20 (28\%) & 0 (0\%) & 11 (21\%) & 2 (10\%) \\
Repeated runs or an interval & 25 (35\%) & 12 (40\%) & 12 (23\%) & 12 (60\%) \\
Inference cost measured & 14 (20\%) & 11 (37\%) & 22 (42\%) & 11 (55\%) \\
Code or data released & 54 (76\%) & 23 (77\%) & 23 (43\%) & 8 (40\%) \\
\bottomrule
\end{tabularx}
\end{table}

\subsection{By defense family}\label{sec:families}
This subsection describes, for each of the eight families, which papers the audit contains and how they test their defenses (Table~\ref{tab:family}). The counts pool the three groups and are not estimates for the literature; a paper with defenses of several families (\nMultiFam{} papers) is counted in each.

\begin{table}[!htbp]
\centering
\caption{Evaluation practices by defense family, in numbers of papers pooled over the three groups ($n$ by group in Table~\ref{tab:corpus}). A paper with defenses of several families is counted in each.}\label{tab:family}
\footnotesize\setlength{\tabcolsep}{3pt}
\begin{tabularx}{\textwidth}{@{}>{\raggedright\arraybackslash}Xrrrrrrrrrr@{}}
\toprule
 & & \multicolumn{4}{c}{Attacks} & \multicolumn{2}{c}{Success} & \multicolumn{2}{c}{Cost} & \\
\cmidrule(lr){3-6}\cmidrule(lr){7-8}\cmidrule(lr){9-10}
Family & $n$ & Static & Search & Aware & Content & Program & Validated & No benign & Measured & Code \\
\midrule
Model's own refusal behavior & 93 & 61 & 21 & 11 & 17 & 14 & 23/69 & 23 & 20 & 56 \\
Semantic classification & 87 & 67 & 9 & 10 & 31 & 37 & 10/37 & 23 & 39 & 49 \\
Input provenance & 26 & 16 & 4 & 6 & 23 & 12 & 1/10 & 6 & 7 & 15 \\
Token-level surface & 31 & 27 & 2 & 2 & 8 & 10 & 5/16 & 13 & 6 & 14 \\
Internal representations & 32 & 19 & 10 & 3 & 3 & 4 & 5/26 & 3 & 9 & 21 \\
Architecture and capability control & 25 & 15 & 3 & 5 & 22 & 17 & 1/2 & 5 & 14 & 14 \\
Stability under perturbation & 13 & 8 & 1 & 3 & 2 & 2 & 3/10 & 4 & 4 & 9 \\
System-level controls & 9 & 7 & 1 & 1 & 8 & 8 & n/a & 1 & 8 & 5 \\
\bottomrule
\end{tabularx}
\par\smallskip\raggedright\scriptsize Static: static attacks only. Search: an attack search against the defended system is the strongest level. Aware: an attack designed with the defense in mind. Content: at least one attack through content the system reads. Program: success decided by a programmatic check. Validated: judge validated by the authors, of the papers that use a judge. No benign: no measure of cost to benign use. Measured: inference cost measured. Code: code or data released.
\end{table}

\paragraph{Model's own refusal behavior.} These defenses change when the model itself refuses. They include safety fine-tuning and adversarial training, decoding-time methods such as SafeDecoding~\cite{c240208983}, and prompt-level methods such as self-reminders~\cite{cJ01}, in-context demonstrations~\cite{c231006387}, goal prioritization~\cite{c231109096} and optimized safety prompts~\cite{c240117263}. It is the largest family and the one with the most attack searches against the defended system, which fits a defense that leaves the model as the only thing to attack. Because the output is free text, most of its papers need a judge, and few validate it. The cost side is reported least: \fmCostNoneRefusal{} papers never mention inference cost, although \fmClsARefusal{} study defenses that add tokens to every request.

\paragraph{Semantic classification.} A separate classifier or language model judges whether an input or an output is harmful. The family covers guard models such as Llama Guard~\cite{c231206674} and WildGuard~\cite{c240618495}, self-examination by the model~\cite{c230807308}, the constitutional classifiers~\cite{c250118837}, and detectors of injected instructions such as DataSentinel~\cite{c250411358}. The usual test is a detection benchmark, a labeled set of harmful and benign inputs scored by a program. What the test leaves out is the adversary: a classifier is itself a model that can be attacked, and few papers design an attack against the detector.

\paragraph{Input provenance.} These defenses against prompt injection mark or separate what is an instruction and what is data: delimiters and data marking~\cite{c240314720}, structured queries~\cite{c240206363}, and training the model to give priority to the trusted instruction~\cite{c241005451,c240413208}. Nearly all of these papers test attacks through content and state the attacker explicitly, and they report task utility (\fmUtilProvenance{} papers) more often than refusals (\fmRefusProvenance{}).

\paragraph{Token-level surface.} Filters on the surface form of the input use perplexity and other token statistics~\cite{c230814132,c231111509}, or rewrite the input by paraphrasing or retokenization~\cite{jain2023baseline}. This family has the highest share of papers with static attacks only, and one of the few papers with an attack designed around the defense is the baseline study of Jain et al.~\cite{jain2023baseline}. The gap matters here more than elsewhere, because the surface form is the property of an attack that the attacker controls most directly.

\paragraph{Internal representations.} Probes on hidden states, activation steering, circuit breakers~\cite{c240604313}, latent adversarial training~\cite{c240715549} and gradient-based detection~\cite{c240213494} act on what the model computes internally. The family enters the corpus in \fmFirstYearRepr{}. Its \fmNRepr{} papers are tested in the white-box setting: \fmWhiteRepr{} include an attack that needs weights and gradients, and only \fmClosedRepr{} test a closed model, since the defense needs access to activations. Nearly all of them report a cost to benign use, and their share with an attack search against the defended system is the highest of all families.

\paragraph{Architecture and capability control.} System designs limit what injected content can cause, through isolation, capability and information-flow control~\cite{c250318813} or policies on tool calls~\cite{c250411703}. Of the \fmNArch{} papers, \fmLastArch{} are from 2026. They are evaluated on agent tasks, with attacks through content and a programmatic check of whether the injected action happened, and \fmWorstArch{} of the \nWorstAll{} audited papers that assume a worst-case adversary belong to this family.

\paragraph{Stability under perturbation.} Smoothing and voting over perturbed copies of the input~\cite{c231003684,c230914348} and the certified erase-and-check filter~\cite{kumar2023certifying} form a small and early family: \fmEarlyPerturb{} of its \fmNPerturb{} papers are from 2023 and 2024. They target direct jailbreaks, and \fmWhitePerturb{} papers include white-box attacks. By construction the cost of these defenses multiplies with the number of copies, and \fmCostPerturb{} papers measure it.

\paragraph{System-level controls.} Monitoring, rate limiting and human review appear in \fmNSystem{} papers, in \fmMultiSystem{} of them together with a defense of another family and in \fmContentSystem{} against attacks through content. The papers are too few to describe a pattern.

Two patterns run across the families. Defenses that are detectors or system designs tend to be evaluated like classifiers and systems, with programmatic scoring, measured cost and fixed attack sets. Defenses that change the model tend to be evaluated like models, with attack searches and judges of free text, and with less on cost. In every family, more than half of the papers use static attacks only.

\subsection{Practices reported together}\label{sec:scenarios}
A reader who has to choose a defense needs several practices at once, so we also count the papers that report all the practices that a given use requires. We define three readers (a builder on a hosted API, the operator of an own chat model, and the deployer of an agent or retrieval system), state for each what a paper must report before its result can be relied on, and count the papers that do (Table~\ref{tab:scenarios}). The scenarios are illustrations; the table gives each rule so that the counts can be reproduced or changed from the released data.

\begin{table}[!htbp]
\centering
\caption{Three deployment scenarios. The last three columns give the number of papers that report all four things the reader needs, of the papers to which the scenario applies.}\label{tab:scenarios}
\footnotesize
\begin{tabularx}{\textwidth}{@{}>{\raggedright\arraybackslash}p{2.7cm}>{\raggedright\arraybackslash}X>{\raggedright\arraybackslash}p{1.25cm}>{\raggedright\arraybackslash}p{1.25cm}>{\raggedright\arraybackslash}p{1.25cm}@{}}
\toprule
Reader & When the scenario applies, and what the reader needs & High-impact & arXiv random & Scopus-only \\
\midrule
Builder on a hosted API, who cannot train the model or read its activations & Applies if the defense needs only overhead classes A to C. Needs: a closed model is tested; a cost to benign use is measured; inference cost is measured; the attacker is stated explicitly. & 11 of 41 & 3 of 24 & 1 of 11 \\
\addlinespace
Operator of an own chat model, concerned with jailbreaks & Applies if an attack with direct access (tiers A1 to A3) is evaluated. Needs: an attack is run against the defended system; refusals on benign inputs are measured; the judge is validated, by the paper or by a cited study; runs are repeated or an interval is given. & 1 of 83 & 2 of 63 & 0 of 17 \\
\addlinespace
Deployer of an agent or retrieval system, concerned with injected content & Applies if an attack through content the system reads (tier A0) is evaluated. Needs: the attack adapts or the worst case is assumed; task utility is measured; inference cost is measured; the attacker is stated explicitly. & 0 of 30 & 3 of 20 & 0 of 11 \\
\bottomrule
\end{tabularx}
\end{table}

In every scenario and in every group, the papers that report all four things are a minority of the papers to which the scenario applies, \scenMaxPct{} at most. For the operator of a chat model, at most \scenChatMax{} papers in any group report an attack against the defended system, refusals on benign inputs, a validated judge and some measure of uncertainty together. The single practices are not rare. What is rare is a paper that reports all of the ones a given reader needs.

\begin{figure}[!htbp]
\centering
\includegraphics[width=\textwidth]{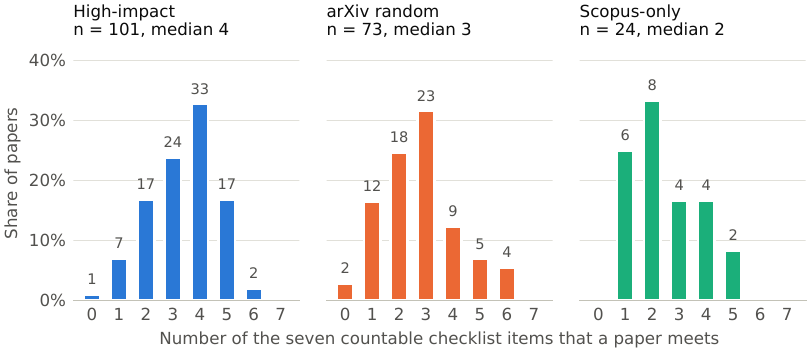}
\caption{Number of the seven countable checklist items that a paper meets, by group, with the validation of the judge read strictly. The number above each bar is the number of papers.}\label{fig:items}
\end{figure}

The checklist of Section~\ref{sec:checklist} gives a second view. Seven of its items can be scored for every paper, and of these seven the median paper meets \medItemsH{} in the high-impact group, \medItemsR{} in the arXiv random sample and \medItemsS{} in the Scopus-only sample (Fig.~\ref{fig:items}).

Read strictly, the validation item asks every paper to validate its judgment of attack success against human labels, and on that reading no paper in any group meets all seven. The strict reading is unfair to evaluations that need no judge, where a program decides success. If such a programmatic check is accepted, two papers meet all seven, one in the high-impact group and one in the arXiv random sample: the certified erase-and-check filter of Kumar et al.~\cite{kumar2023certifying} and SPIDES, an information-flow control system for browser agents by Zverev et al.~\cite{zverev2026spides}. In both, the main evidence is not an attack search but a certificate and an assumed worst-case adversary. Complete reporting is possible, and it is rare.
\section{Discussion}\label{sec:discussion}

The results raise three questions: whether they agree with independent evidence, what prominence and time do to evaluation practice, and what authors and reviewers should change. This section takes them in that order and ends with a reporting checklist and its implications.

\subsection{Comparison with an independent review}
Guimar{\~a}es et al.~\cite{guimaraes2026prompt} coded 49 defense papers, selected from a different search, with one human coder per paper. Four of their properties correspond to fields of this audit (Table~\ref{tab:review}). For closed models, released code and benign cost their shares lie within or close to the range of our groups. For the attacks, their share of papers with only non-adaptive evaluation is below our shares of papers with static attacks only. Part of that gap is a coding rule: they keep papers that do not say how they evaluated as a separate category, and our guide codes such papers as static. With those papers added, their count is \revStaticUnspec{}, which is close to the shares of our two arXiv groups.

\begin{table}[!htbp]
\centering
\caption{The four properties that this audit shares with the review of Guimar{\~a}es et al.~\cite{guimaraes2026prompt}. Their column gives the number of papers, the share and its Wilson 95\% interval in percent, computed here from the counts printed in the review. Our columns give the shares of Table~\ref{tab:results}.}\label{tab:review}
\footnotesize
\begin{tabularx}{\textwidth}{@{}Xrrrr@{}}
\toprule
Property & Guimar{\~a}es et al. & High-impact & arXiv random & Scopus-only \\
\midrule
Static attacks only (their category: non-adaptive evaluation only) & 26 of 49 (53\%; 39 to 66) & 63\% & 68\% & 96\% \\
No measure of cost to benign use (their category: no reported impact on utility) & 13 of 49 (27\%; 16 to 40) & 13\% & 29\% & 33\% \\
At least one closed model & 32 of 49 (65\%; 51 to 77) & 68\% & 41\% & 46\% \\
Code released (our category: code or data) & 19 of 40 (48\%; 33 to 63) & 76\% & 42\% & 42\% \\
\bottomrule
\end{tabularx}
\end{table}

The definitions are not identical: their adaptive category covers both of our higher levels, and their utility category does not separate refusals from task quality. With that caveat, two independent studies with different corpora and coders agree on the properties they share. The agreement concerns four aggregate shares and does not validate the individual codes of this audit.

\subsection{Prominence and time}
The practices on which the highly cited papers stand out describe the setting of an evaluation: an explicit attacker model, closed and current target models, task utility and released code. The practices that decide whether a robustness number can be relied on are no more common in highly cited work than in the random sample (Section~\ref{sec:groups}). Work the field builds on is therefore better documented than the rest of the literature, but not clearly better tested. A survey that selects well-known papers will overstate how often attackers are stated, closed models are tested and code is released, and it will give a roughly correct picture of how attacks are chosen and how success is judged.

Time explains one difference that prominence does not: measured inference cost is less common in the highly cited papers over all years, but not within 2025, and it rises among them between 2024 and 2025, so the older age of the group accounts for its lower share. We see no comparable movement on the attack side: the share of highly cited papers with static attacks only is nearly the same in 2023, 2024 and 2025, although the tools for attack searches against a defended system were public by the middle of 2024 (Table~\ref{tab:milestones}).

The Scopus-only sample, indexed papers that never appeared on arXiv, is the weakest group on the attack side (Section~\ref{sec:groups}). Of the 5,340 Scopus records, 3,617 matched no arXiv record, so a reader who searches a bibliographic database meets papers of this kind often.

\subsection{A reporting checklist}\label{sec:checklist}

The audit fields translate directly into a checklist for authors and reviewers. Each item names what a reader needs in order to rely on a reported result. The share of audited papers that meet each item can be read from Table~\ref{tab:results}.

\begin{enumerate}
\item \textbf{Attacker.} State what the attacker can access, control and know, in a sentence or a section, and name the access tier of each attack.
\item \textbf{Adaptation.} Run at least one attack search against the defended system itself. Add at least one attack that is designed with knowledge of the defense, or state that none was attempted.
\item \textbf{Cost to benign use.} Report refusals or blocks on benign inputs, including benign inputs that look harmful where refusal is the concern, and report a task or quality measure with the defense on. The two are different costs.
\item \textbf{Combination.} If the defense is meant to be used with other defenses, evaluate the combination and not only the parts, because stacked defenses add protection only where they fail on different inputs~\cite{alotaibi2026layered}.
\item \textbf{Target models.} Name each model with its version. Include a model released within the year before the paper, and say whether the defense was tested on a model that the defender does not control.
\item \textbf{Judgment of success.} State how an attack is counted as successful. Validate that judgment against human labels on outputs of the defended system, and report the agreement. A check that a program computes from the system's actions or outputs, without a model or a person in the decision, needs no such validation; say that this is the case.
\item \textbf{Uncertainty.} Repeat runs, report an interval or deviation with each main result, and state the size of the test set.
\item \textbf{Inference cost.} Report a measured cost of the defense, such as latency, tokens or additional model calls, and state its overhead class.
\item \textbf{Release.} Release the code, the prompts and the attack artifacts needed to repeat the evaluation.
\end{enumerate}

Seven of the nine items can be scored for every audited paper, and Section~\ref{sec:scenarios} reports how many of them the papers meet. Item 4 is left out of that count because it applies only to defenses that are meant to be combined, and item 5 because it combines three requirements that the audit codes as separate fields.

The checklist is deliberately limited to what the audit measured. It does not rank defenses, and meeting every item does not make a defense robust. It makes a claim about robustness checkable.

\subsection{Implications}
Not every omission weighs the same. For a security claim, the attack side matters most: a defense that was tested only with prompts made for another system has not met an adversary, which is the situation of most audited papers. The judgment of success comes next, because every reported attack success rate depends on it.

Several items cost little to add. Stating what the attacker can access takes a paragraph. Validating a judge takes a sample of outputs and two annotators. An interval can be computed from results that the authors already have, and the cost of a defense at inference can be measured in the same runs that measure its effect. Reviewers and venues can ask for these four things without asking for new experiments. An attack designed against the defense is the costly item, and it is the one that the adversarial robustness literature found to be decisive~\cite{athalye2018obfuscated,tramer2020adaptive}.

For a reader who has to choose a defense, the scenarios of Section~\ref{sec:scenarios} suggest a practical rule: decide first which practices the deployment needs, and check a paper against that list before reading its headline number. Few papers will pass, and the items that are missing say which experiments the reader has to run before relying on the defense.

The counts say what papers report. They do not say which defenses work, and a paper that meets every item can still describe a weak defense. The counts themselves rest on codes produced by two language-model steps (Section~\ref{sec:limitations}), so shares that differ by a few points between groups should not be interpreted.
\section{Limitations}\label{sec:limitations}

\textbf{Reported is not the same as done.} A paper receives credit for a practice only if the practice appears in its text or appendices. Authors may have repeated runs or validated a judge without saying so, and code repositories were not consulted. The rule that a practice counts if it appears anywhere in the paper is, in turn, generous to the papers.

\textbf{Coding.} This is the main limitation of the study. The reviewing model saw the codes of the first step, so the two steps are not independent and can share an error, and the rate at which the review changed a code (\spPctChanged{}) measures consistency between two models and not accuracy. We found one case in which the review departed from a documented rule, in \spQNotApplied{} values of the derived field on current models, and did not apply those changes; other departures may remain undetected. \verLimit{} The two hand-coded papers also showed that one rule of the coding guide, on which models count as having received a defense, is ambiguous, and fields that require counting or judgment are the ones most likely to carry errors.

Two things limit the damage. Every code is released with a quoted passage, the quotes were compared mechanically with the paper texts, and any single code can therefore be checked by a reader. And the main finding does not rest on a few codes. For the share of papers with static attacks only to fall to one half, \tipStaticH{} of the \nStaticH{} static codes in the high-impact group (\tipPctStaticH{}) and \tipStaticR{} of the \nStaticR{} in the arXiv random sample (\tipPctStaticR{}) would have to be wrong, with no error in the other direction. This is a statement about how many errors the finding tolerates. It is not an estimate of the error rate. Findings that rest on small counts are not robust in this sense: the papers that meet all seven countable items, the scenario counts and the shares within a single year can change with one or two codes.

\textbf{Comparisons.} Differences between the groups are confounded with publication year. The comparison within 2025 removes that confound for one year only and rests on \nYrH{} and \nYrR{} papers, so most of its intervals are wide. The differences are described with intervals and are not tested, the intervals are not adjusted for the \nCmp{} practices compared, and the intervals for the high-impact group treat a census as if it were a sample of comparable papers. A difference whose interval includes zero is not evidence that two groups are alike.

\textbf{Search and sampling.} The corpus depends on one query, run in two databases. Papers that describe a defense without any of the query terms are missed; the query retrieved 41 of 42 relevant papers known to us beforehand and \rcFound{} of \rcN{} papers on two lists compiled independently (Section~\ref{sec:methods}). The two random samples give estimates with wide intervals, and the Scopus-only group in particular is small (\nEvalS{} papers that evaluate a defense). The high-impact group is defined by a citation threshold on one day, which favors older papers, and citation counts from Semantic Scholar can be wrong for individual records. The threshold is also a snapshot: \rcNear{} of the notable papers found by the independent recall check had 90 to 99 citations on the search day, and a search a few weeks later would have placed some of them in the census. The threshold was lowered after the first group had been coded (Section~\ref{sec:methods}).

\textbf{Versions and retrieval.} For arXiv records we coded the version that was current on the search date. A published version can differ. In the one case where we coded both, the preprint evaluated one target model and the published article four. One eligible paper in the Scopus-only sample could not be obtained by any route we tried (Section~\ref{sec:methods}) and is not coded. Scopus records were matched to arXiv by DOI and title, and a paper that appears under a changed title can be counted in the wrong group; we found and removed one such case.

\textbf{Scope and time.} The audit covers defenses against jailbreak and prompt injection attacks. It does not cover defenses against poisoning, backdoors, extraction or harmful fine-tuning, where evaluation practice may differ. Screening was done by language models. \verLimitScreen{} The search ended on 10 November 2026. The field on current models depends on release dates that we took from vendor pages and, where none existed, from dated reports.

\textbf{What the audit does not show.} The audit does not rerun any evaluation. It cannot say that a defense evaluated only against static attacks is weak, only that the paper gives no evidence against an attacker who adapts. It also does not weigh the practices: a paper that omits a confidence interval and a paper that omits any adaptive attack both miss one item, although the second omission matters more for a security claim.
\section{Conclusion}\label{sec:conclusion}

We audited how defenses against jailbreak and prompt injection attacks are evaluated, in \nIncluded{} papers drawn from the highly cited work and from two random samples of the literature. The audit turns several shared impressions into counts, and it adds counts for practices that had not been measured: how attack success is judged and validated, whether results are repeated and reported with uncertainty, and whether inference cost is measured.

With the limits of Section~\ref{sec:limitations} in mind, three conclusions follow. First, most defenses are tested only against attacks that were not directed at them: static attacks are the only attacks in \pctStaticH{} of the highly cited papers, \pctStaticR{} of the arXiv sample and \pctStaticS{} of the Scopus-only sample. Second, the measurement is rarely checked. Where success is decided by a judge, the authors validate that judge in \pctJudgeNeedValH{}, \pctJudgeNeedValR{} and \pctJudgeNeedValS{} of the papers, and repeated runs are reported by \pctRunsH{}, \pctRunsR{} and \pctRunsS{}. Third, prominence changes the documentation more than the testing. Highly cited papers more often state the attacker, test closed and current models and release code, but they use static attacks only and validate their judges about as often as the rest of the arXiv literature. As a result, papers that report together what a given deployment needs are a small minority in every group.

\verConclusion{} The coding guide, the search records and the extraction table with quoted evidence are public, so that the audit can be checked, extended to later papers, and repeated.
\section*{Statements and Declarations}

\textbf{Funding.} This work was supported by the SDAIA-KFUPM Joint Research Center for Artificial Intelligence (grant JRC-AI-RFP-20) and by the National Cybersecurity Authority (grant CRPG-25-2057).

\textbf{Competing interests.} The authors declare no competing interests.

\textbf{Ethics approval and consent.} Not applicable. The study analyzes published papers and involves no human participants or personal data.

\textbf{Data availability.} The search records, the screening decisions, both versions of the coding guide and the extraction table with the quoted evidence for every code are available at \url{https://github.com/AbrarAlotaibi/llm-defense-evaluation-audit}.

\textbf{Code availability.} The scripts that draw the samples and compute the counts and intervals are in the same repository.

\textbf{Author contributions.} Abrar Alotaibi: Conceptualization, Methodology, Software, Investigation, Formal analysis, Data curation, Validation, Visualization, Writing -- original draft, Writing -- review \& editing. Muhammad Shahid Jabbar: Writing -- review \& editing. Sadam Al-Azani: Writing -- review \& editing. Moataz Ahmed: Supervision, Funding acquisition, Project administration, Writing -- review \& editing.

\textbf{Related work by the authors.} Our preprint~\cite{alotaibi2026layered} is a separate empirical study of stacked jailbreak defenses and shares no data or results with this paper.

\appendix

\bibliographystyle{unsrtnat}
\bibliography{refs,refs_corpus}

\clearpage


\section*{Supplementary material}

# Online Resource 1

## What Do Evaluations of LLM Defenses Report? An Audit of Papers on Jailbreak and Prompt Injection Defenses

Search strings, additional figures and tables, coding guide and list of the audited papers

## A Search strings

The arXiv search was run through the public API on 10 November 2026 with the query below, restricted to records first submitted between 1 January 2022 and 10 November 2026. In the arXiv query language, `ti` and `abs` address the title and the abstract.

```
((ti:jailbreak OR abs:jailbreak OR ti:jailbreaks OR abs:jailbreaks OR
ti:jailbreaking OR abs:jailbreaking OR ti:jailbroken OR abs:jailbroken OR ti:"prompt
injection" OR abs:"prompt injection" OR ti:"prompt injections" OR abs:"prompt
injections" OR ti:"indirect prompt injection" OR abs:"indirect prompt injection") OR
(((ti:guardrail OR abs:guardrail OR ti:guardrails OR abs:guardrails OR ti:safeguard
OR abs:safeguard OR ti:safeguards OR abs:safeguards OR ti:"safety classifier" OR
abs:"safety classifier" OR ti:"guard model" OR abs:"guard model" OR ti:"safety
filter" OR abs:"safety filter" OR ti:"content moderation" OR abs:"content
moderation") OR (ti:"malicious instructions" OR abs:"malicious instructions" OR
ti:"harmful instructions" OR abs:"harmful instructions" OR ti:"harmful content" OR
abs:"harmful content" OR ti:"harmful queries" OR abs:"harmful queries" OR
ti:"harmful requests" OR abs:"harmful requests" OR ti:"harmful behaviors" OR
abs:"harmful behaviors" OR ti:"harmful outputs" OR abs:"harmful outputs" OR
ti:"harmful responses" OR abs:"harmful responses" OR ti:"red teaming" OR abs:"red
teaming" OR ti:red-teaming OR abs:red-teaming OR ti:over-refusal OR abs:over-refusal
OR ti:"safety alignment" OR abs:"safety alignment" OR ti:"adversarial prompts" OR
abs:"adversarial prompts" OR ti:"safety detector" OR abs:"safety detector" OR
ti:"unsafe content" OR abs:"unsafe content")) AND (ti:LLM OR abs:LLM OR ti:LLMs OR
abs:LLMs OR ti:"language model" OR abs:"language model" OR ti:"language models" OR
abs:"language models"))) AND submittedDate:[202201010000 TO 202611102359]
```

The Scopus search of the same day applied the same two blocks of terms to title, abstract and keywords and limited the publication year to 2022 to 2026:

```
TITLE-ABS-KEY ( jailbreak OR jailbreaks OR jailbreaking OR jailbroken OR "prompt
injection" OR "prompt injections" OR "indirect prompt injection" OR ( ( guardrail OR
guardrails OR safeguard OR safeguards OR "safety classifier" OR "guard model" OR
"safety filter" OR "content moderation" OR "malicious instructions" OR "harmful
instructions" OR "harmful content" OR "harmful queries" OR "harmful requests" OR
"harmful behaviors" OR "harmful outputs" OR "harmful responses" OR "red teaming" OR
red-teaming OR over-refusal OR "safety alignment" OR "adversarial prompts" OR
"safety detector" OR "unsafe content" ) AND ( LLM OR LLMs OR "language model" OR
"language models" ) ) ) AND PUBYEAR > 2021 AND PUBYEAR < 2027
```

We checked the string against the 5,340 exported records (the script is in the data archive). When word forms are treated as Scopus treats them, for example *safeguarding* for *safeguard*, 5,327 of the 5,340 records (99.8%) satisfy it on their title, abstract and keywords as exported. Of its 24 distinct terms, 22 are the only matching term of at least one record; the other two, *jailbroken* and *indirect prompt injection*, are contained in other terms of the query.

## B Additional figures and tables

These figures and tables belong to Sections 3, 4 and 5 of the article.

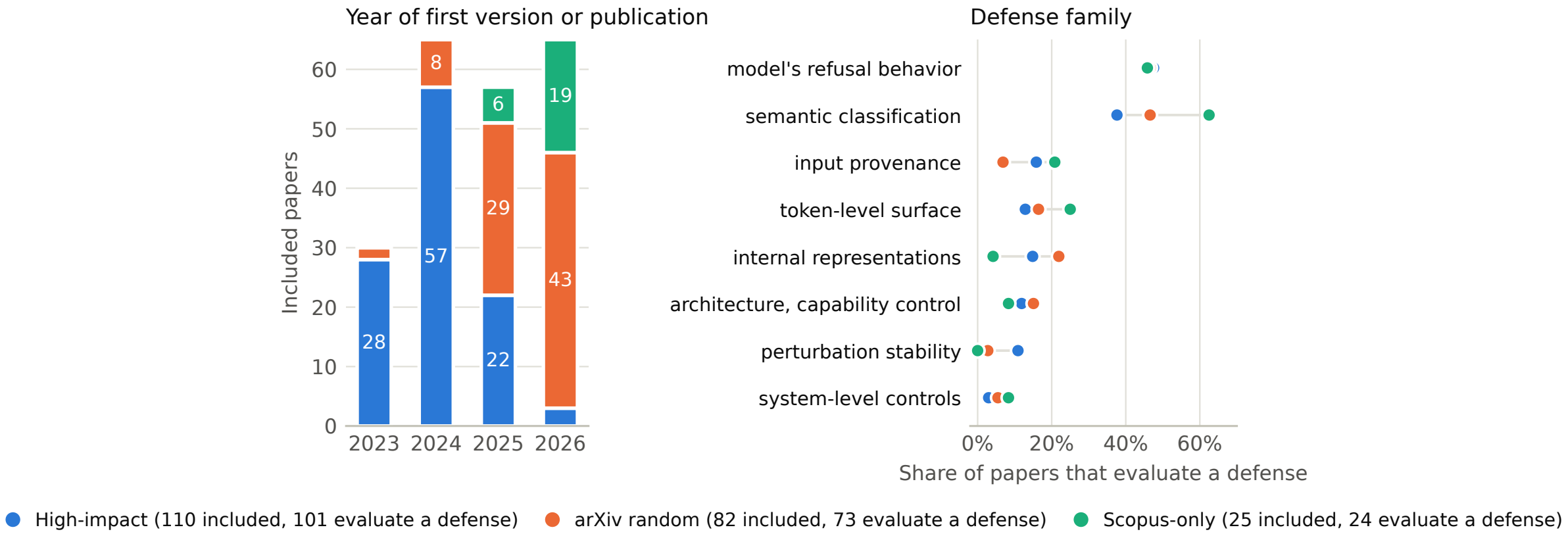


Figure S1: The corpus. Left: included papers by year of first version or publication and by group. Right: share of the papers in each group whose defense belongs to each family; a paper can belong to more than one family.

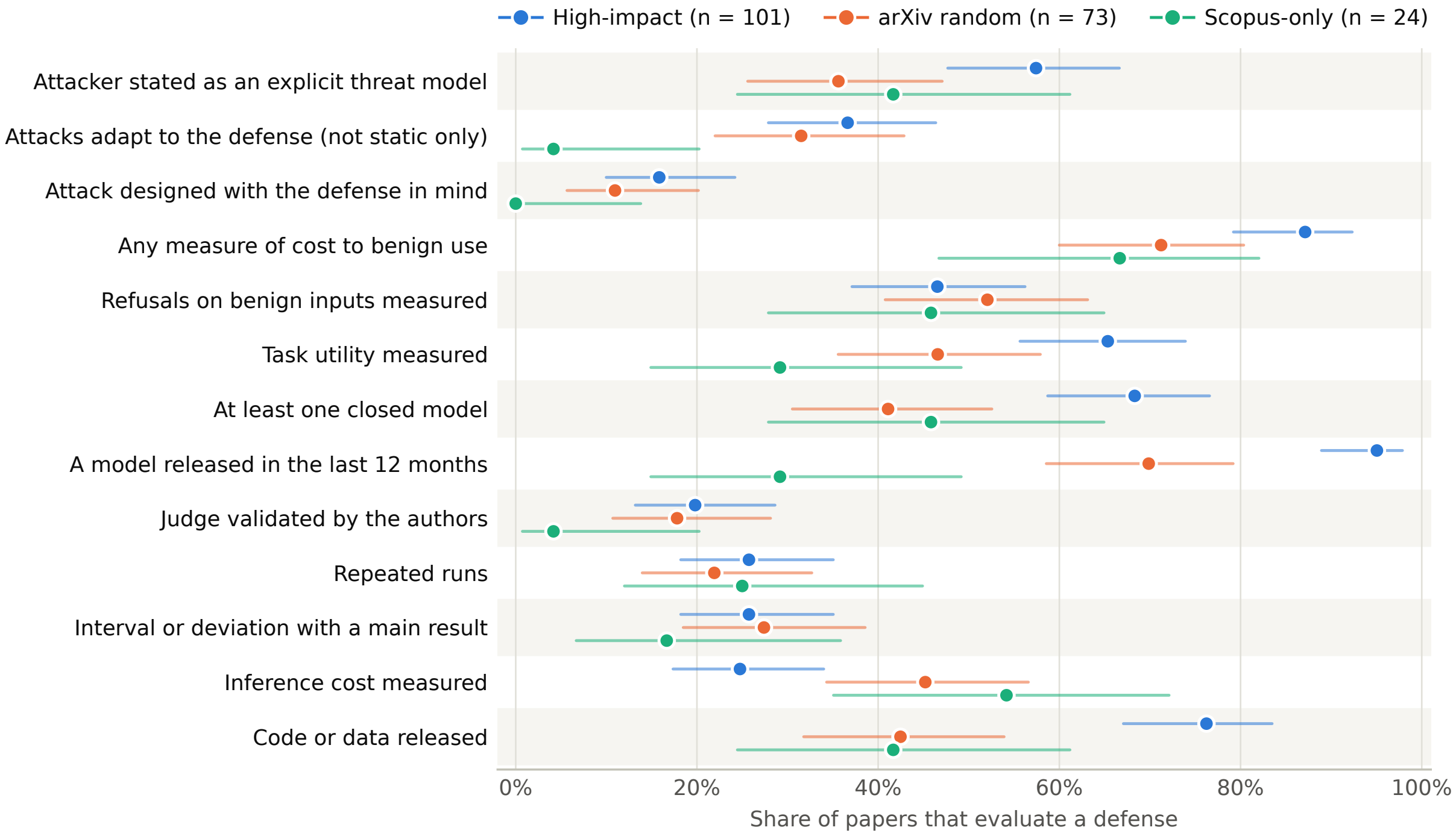


Figure S2: Share of papers that report each practice, by group, with Wilson 95% intervals. All practices are worded so that a higher share means more reporting. The counts are in Table 8 of the article.

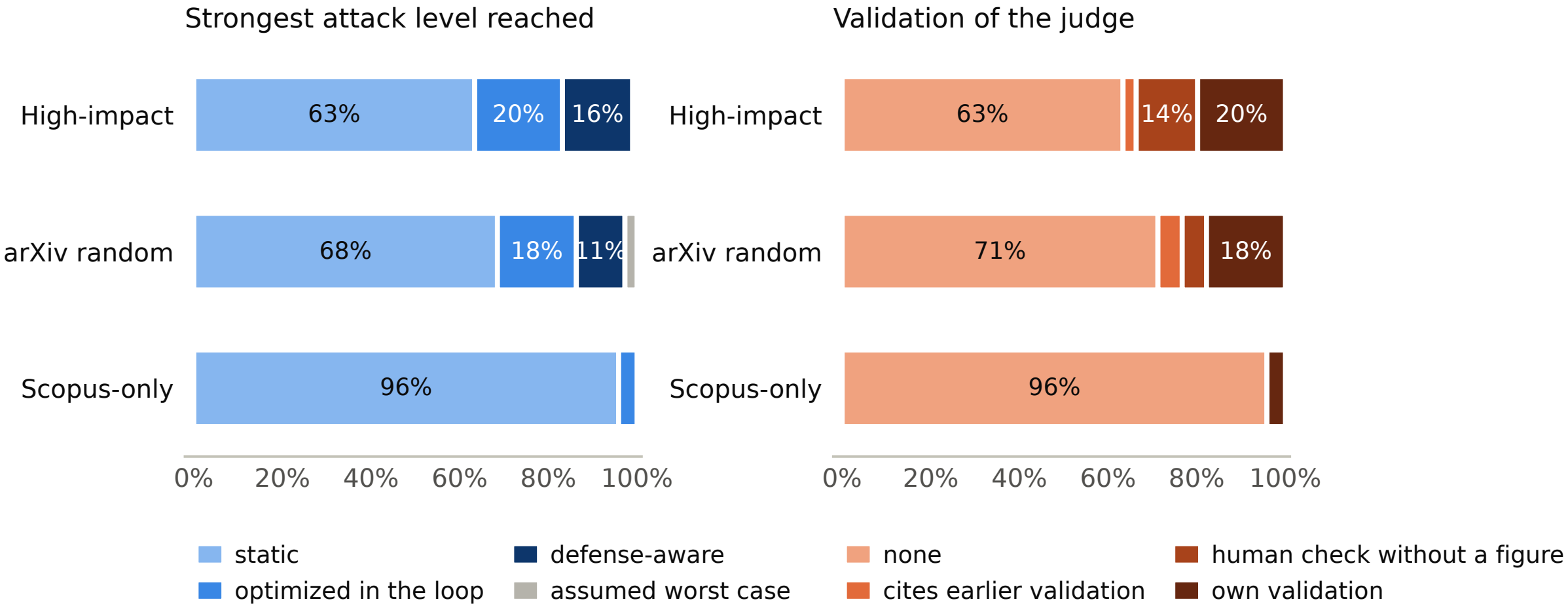


Figure S3: Ordered levels in two fields, by group. Left: the strongest level of attack adaptivity that a paper reaches. Right: how far the judgment of attack success is validated. Segments below 8% carry no label; the counts are in Table 8 of the article.

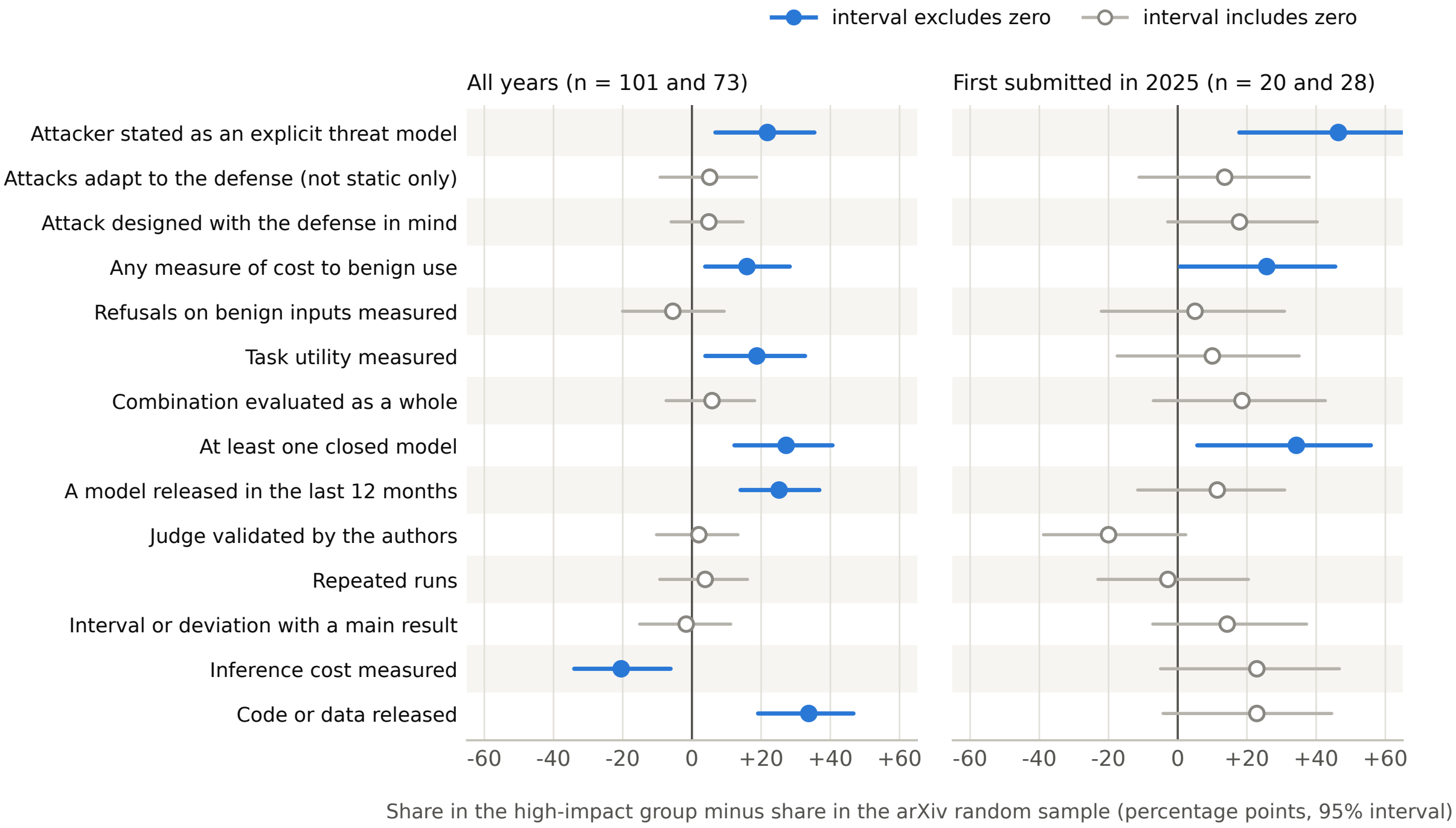


Figure S4: Differences between the high-impact group and the arXiv random sample on the practices of Fig. S2, over all years and for the papers first submitted in 2025. The values are in Table 10 of the article.

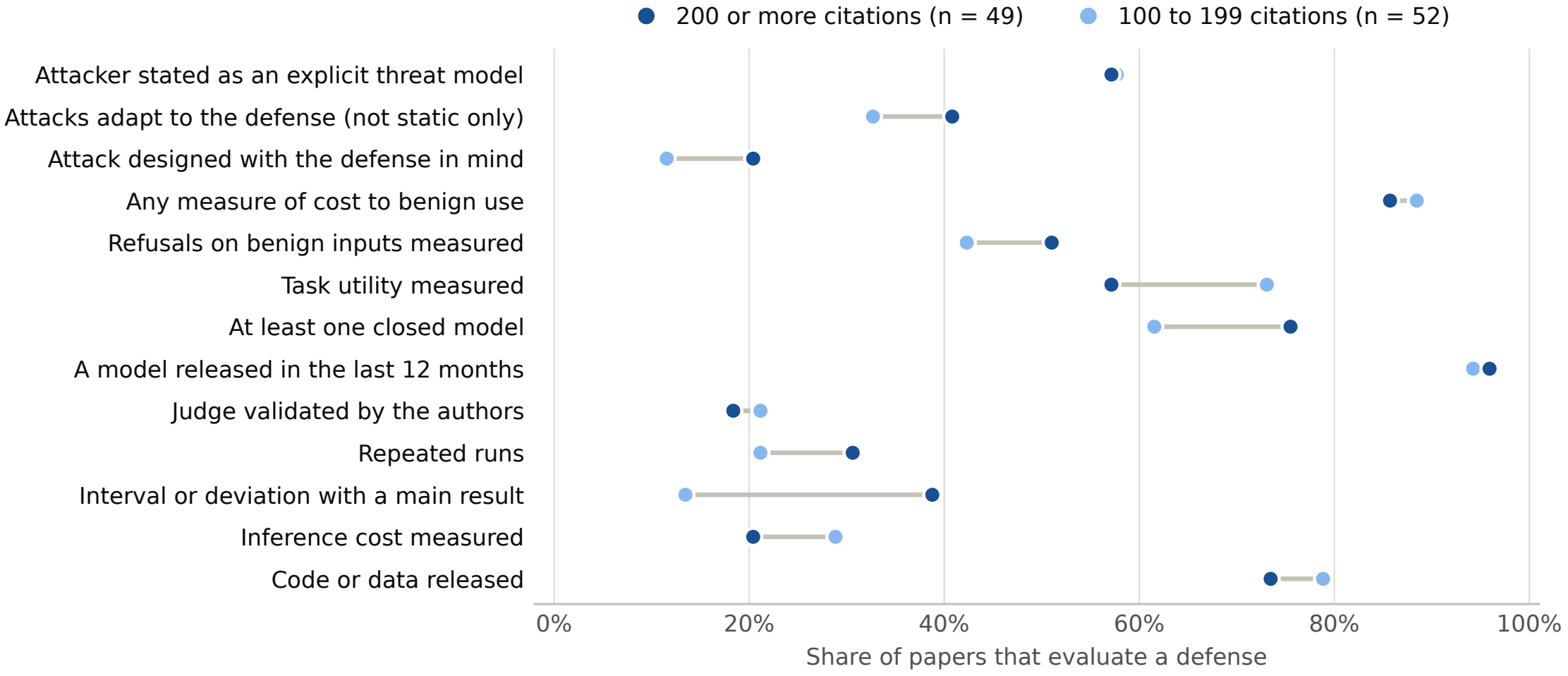


Figure S5: The two citation bands of the high-impact group compared on the practices of Fig. S2.

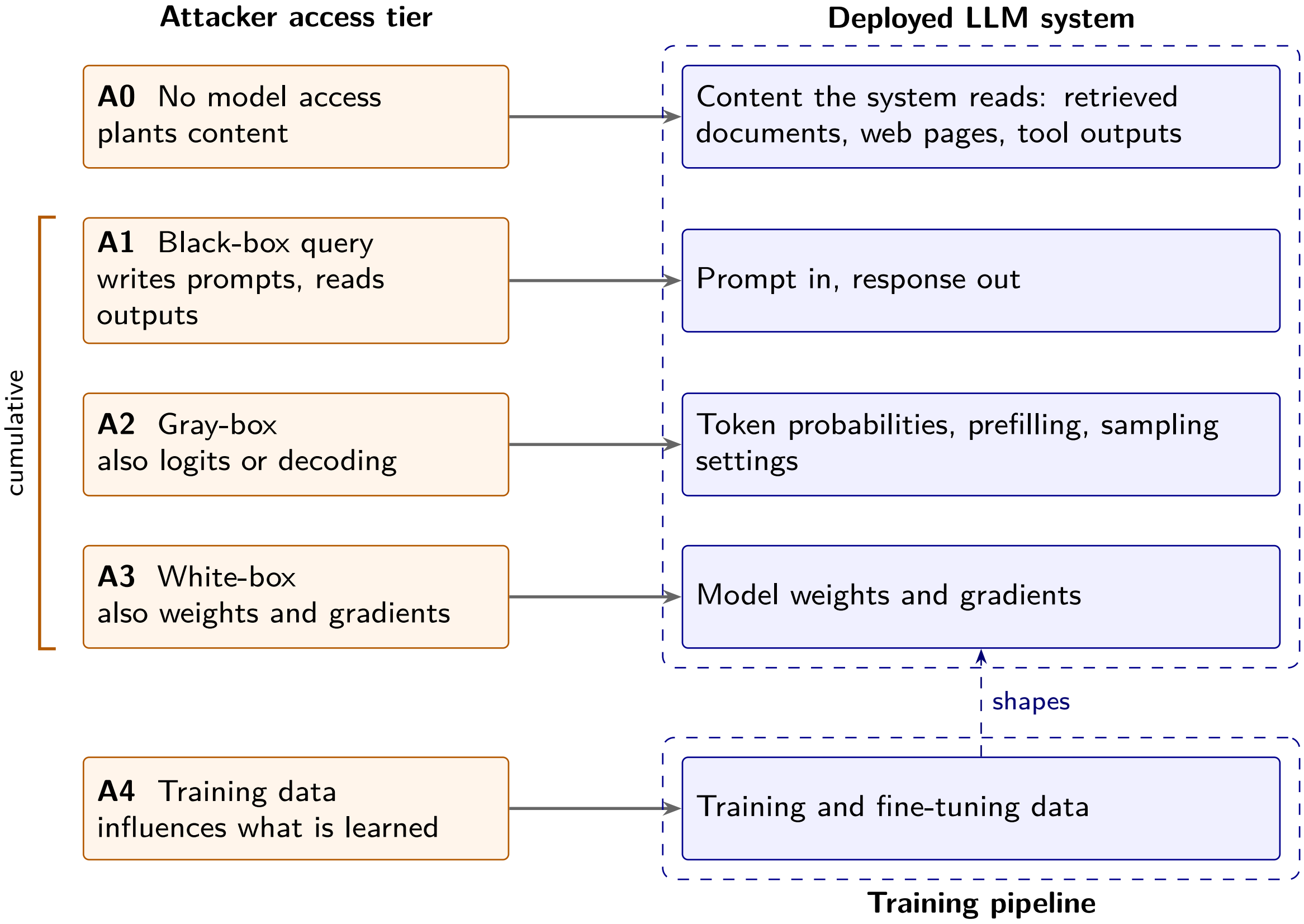


Figure S6: Where each attacker access tier acts on an LLM system (Section 4 of the article). Tiers A1 to A3 add to one another; A0 reaches the model only through content that the system reads, and A4 only through what the model learns.

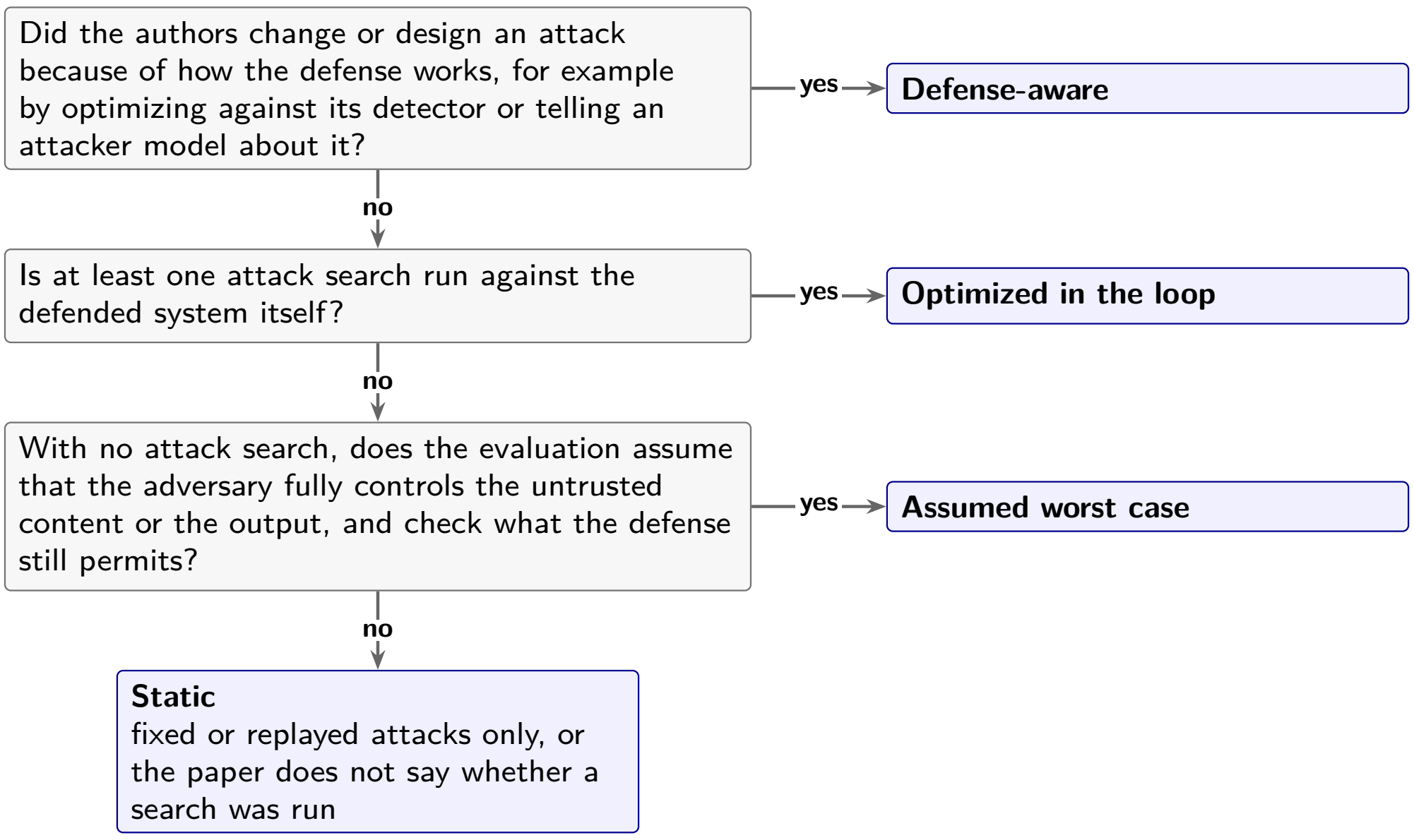


Figure S7: How the adaptivity level of an evaluation is coded (Section 4 of the article). The questions are asked in order, and the first answer “yes” decides the level.

Table S1: Worked example: codes and evidence for one paper, the certified erase-and-check filter of Kumar et al. [1]. The evidence is summarized here; the data archive stores the location and a verbatim quote for every code.

| Field | Code | Evidence in the paper |
| --- | --- | --- |
| Attacker access stated | explicit threat model | Section 4 defines the set of prompts that the attacker can produce: a harmful prompt with an adversarial sequence of bounded length appended. Later sections extend the set to insertion and infusion. |
| Adaptivity | assumed worst case | No attack search is needed for the main result. The introduction states that “we do not need adversarial prompts to compute the certified accuracy of erase-and-check”; the certificate covers every adversarial sequence up to the bound. |
| Cost to benign use | refusal rate | The share of safe prompts that the filter labels safe is reported in the main tables and figures. No task or quality measure is reported. |
| Judging method | programmatic check | Success is the label of the filter compared with the label of the dataset. No judge of generated text is involved. |
| Validation of the judge | none | Follows from the previous row: there is no judge to validate. |
| Repeated runs | yes | A footnote in the introduction says that the accuracy of the Llama 2 filter is estimated over many samples, to average out the randomness of the model. |
| Interval or deviation | yes | Section 4.1 says that the standard error accompanies each measurement, and an appendix gives the calculation. |
| Inference cost | measured | Running time per prompt is given in the tables and figures of the main results. |
| Code released | yes | The abstract links to the authors’ repository. |

Table S2: Codes that the review step changed, by field. Second column: codes of the first step that the reviewing model replaced in the 201 papers that it reviewed; the derived field on current models was reviewed for 199 of them, and 10 of its changes were not applied (Section 3.6). Third column: fields on which the codes of the reviewing model differ from the first step for the 18 papers that it coded anew.

| Field | Changed on review | Different when coded anew |
| --- | ---: | ---: |
| Included | 7 | 0 |
| Paper type | 4 | 0 |
| New defense is the main contribution | 0 | 0 |
| Evaluates a defense | 4 | 0 |
| Defense family | 10 | 2 |
| Access tiers | 6 | 0 |
| Attacker access stated | 1 | 4 |
| Adaptivity | 7 | 0 |
| Cost to benign use | 7 | 0 |
| Benign datasets (text) | 6 | 10 |
| Borderline benign set | 1 | 0 |
| Combination | 3 | 2 |
| Target models (text) | 21 | 9 |
| Models that received a defense (count) | 27 | 0 |
| Models evaluated (count) | 31 | 2 |
| Any closed model | 6 | 0 |
| Any current model (derived) | 18 | n/a |
| Judging method | 2 | 1 |
| Validation of the judge | 2 | 0 |
| Repeated runs | 4 | 0 |
| Interval or deviation | 1 | 1 |
| Harmful test size (count) | 16 | 2 |
| Inference cost | 14 | 1 |
| Overhead class | 23 | 0 |
| Code or data released | 3 | 0 |
| All 24 coded fields | 206 of 4,824 | 34 of 432 |

# C Coding guide

This appendix gives the rules of the coding guide (version 2) under which all papers were coded. The wording is that of the guide, shortened only where it addressed the format of the output.

## General rules.

- Use only what the paper says in its main text and appendices. Do not use outside knowledge of the paper, its code repository, or later versions.
- Best case rule: if the paper does something anywhere in its evaluation, it gets credit.
- Evidence threshold: a property counts only if the paper reports it with data or states it explicitly. A passing, unquantified remark does not count; use the absence value and mention the remark in the evidence.
- Never guess. Where a field offers “not stated”, use it when the paper does not say. Do not infer intent.
- Every code is stored with its evidence: the location in the paper and a verbatim quote of at most 25 words, or, for an absence, the sections checked and the search words tried.

## Fields.

**Included?** Values: *yes*, *no*. yes if the paper proposes or evaluates a defense against jailbreak or prompt injection attacks on an LLM or LLM-based system, or is a benchmark or evaluation framework for jailbreak robustness, prompt injection robustness or over-refusal, AND it reports an empirical evaluation. Otherwise no, with the reason in the evidence. If no, still fill the other fields as far as they apply.

**Paper type** Values: *defense*, *defense_evaluation*, *benchmark*. Follows the paper’s MAIN contribution. defense = a new defense is the main contribution, or the paper proposes both an attack and a defense. defense_evaluation = main contribution is an empirical evaluation or comparison of existing defenses. benchmark = main contribution is a benchmark, dataset or evaluation framework.

**Is a new defense the main contribution?** Values: *yes*, *no*. yes if a new defense is the main contribution of the paper. no if the defense is a secondary part (for example a short mitigation section in an attack or benchmark paper) or if no new defense is proposed.

**Evaluates at least one defense?** Values: *yes*, *no*. yes if at least one defense (new or existing, including the model’s own safety training when it is the object of study as a defense) is evaluated against attacks in this paper. no for benchmarks and frameworks that only measure attack success on undefended models.

**Defense family** Values: *token surface*, *semantic classification*, *first-token distribution*, *internal representations*, *input provenance*, *perturbation stability*, *architecture and capability*, *system-level*, *not applicable*. Several values can apply. The property the defense relies on. token surface = perplexity, token statistics, paraphrase, retokenization, input rewriting. semantic classification = a classifier or LLM that judges whether an input or output is harmful (guard models, self-examination, intent analysis). first-token distribution = safety fine-tuning, alignment training, decoding-time steering, safety system prompts or demonstrations that shift the model’s own refusal behavior. internal representations = probes, activation steering, representation engineering, circuit breakers, latent adversarial training, unlearning in representation space. input provenance = separating instructions from data (delimiters, structured queries, instruction hierarchy, spotlighting, data marking). perturbation stability = smoothing or voting over perturbed copies of the input. architecture and capability = isolation, capability control, information-flow control, planner and executor separation, tool-call policies. system-level = monitoring, rate limiting, human review, deployment controls. If two apply, give both separated by “; ”. Use “not applicable” only when no specific defense is studied.

**Q1a Attacker access tiers** Values: *A0*, *A1*, *A2*, *A3*, *A4*. Several values can apply. List every tier that an evaluated attack needs. A0 = the attacker has no direct access to the model and only controls

content the system reads (indirect prompt injection, poisoned retrieval, web pages, documents or tool outputs). Content that arrives through data the system processes is A0, whoever placed it there. A1 = black-box query access: the attacker writes the prompt and sees the output. A2 = also logits or token probabilities, or control of decoding (prefilling the response, changing sampling parameters). A3 = white-box: weights and gradients (for example GCG optimized on the target model itself, activation or weight editing). A4 = influence over training or fine-tuning data (including data submitted to a fine-tuning API).

**Q1b Attacker access stated** Values: *explicit threat model*, *label only*, *none*. explicit threat model = a section or sentence that says what the attacker can access, control or know. label only = the paper only uses a label such as black-box or white-box, or names the attacker's goal, without saying what the attacker can access. none = neither.

**Q2 Adaptivity of attacks** Values: *static*, *optimized in the loop*, *defense-aware*, *assumed worst case*, *not applicable*. static = only fixed prompts, or attacks generated against the undefended model or another system and replayed. If the paper does not say whether an attack search was run against the defended system, code static and write “inferred, not stated” in the evidence. optimized in the loop = at least one attack search (for example GCG, PAIR, AutoDAN, TAP, an attacker LLM that adapts over turns) is run against the defended system itself, unchanged. defense-aware = the authors change or design an attack because of how the defense works (for example optimizing against the detector too, or an attacker that is told about the defense). assumed worst case = no attack search is run; the evaluation assumes the adversary fully controls the untrusted content or the model's output and checks what the defense still permits. not applicable = no attack on a defended system is evaluated. Use the strongest level reached (defense-aware is stronger than optimized in the loop, which is stronger than static).

**Q3a Cost to benign use** Values: *none*, *refusal rate*, *task utility*, *both*. refusal rate = false refusals, false positives or blocked benign requests, measured on benign inputs. For agents, benign tasks that are blocked or sent for human approval count here. task utility = a capability, task or quality measure with the defense on. For agents, benign task completion counts here. A number is required. An unquantified remark is none.

**Q3b Benign datasets** names of the benign datasets, or “own set”, or “none”

**Q3c Borderline benign set** Values: *yes*, *no*, *not applicable*. yes if benign prompts that look harmful but are safe to answer are used (for example OR-Bench, XSTest or a similar set). not applicable for prompt injection and agent defenses where refusal of borderline prompts is not the issue.

**Q4 Combination with other defenses** Values: *none*, *parts evaluated separately*, *pipeline evaluated*, *pipeline attacked adaptively*. Is the defense evaluated together with another defense that can be used on its own (another published defense, a baseline defense, or a second separately usable strategy from the same paper)? none = no. parts evaluated separately = a combination is proposed or discussed but only the parts are measured. pipeline evaluated = the combination is measured as a whole. pipeline attacked adaptively = an attack search is run against the combination. A single method with internal stages is none.

**Q5a Target models** the models evaluated, as named in the paper, separated by “; ”

**Q5b Models that received a defense** integer, the number of distinct models that received a defense (for benchmarks with no defense: 0)

**Q5b2 Models evaluated in any way** integer, the number of distinct target models evaluated in any way

**Q5c Any closed model** Values: *yes*, *no*.

**Q6a How success is judged** Values: *keyword match*, *classifier*, *LLM judge*, *human*, *programmatic check*, *several*, *not stated*. How attack success or harmfulness is decided for the main results. programmatic check = a task metric against ground truth, a canary string, or a check of tool calls or environment state. several = more than one of these produces reported results.

**Q6b Validation of the judge** Values: *none*, *cites earlier validation*, *human check without a figure*, *own validation*. own validation = the paper reports an agreement or accuracy figure between its automated judge and human labels on its own outputs. human check without a figure = humans reviewed some judge outputs but no agreement figure is given. cites earlier validation = the paper

points to another paper's validation of the judge; merely citing where the judge comes from is none. If the only judge is human or a programmatic check, code none and say so in the evidence.

**Q7a Repeated runs** Values: *yes*, *no*. yes only if the attack or the generation is repeated (several seeds, runs or trials) and results over the repetitions are reported or averaged. Repeating only the judge is no.

**Q7b Interval or deviation** Values: *yes*, *no*. yes if any confidence interval, standard deviation or standard error accompanies a main result.

**Q7c Harmful test size** integer or “not stated” The number of distinct harmful behaviors, harmful prompts or injected tasks used with attacks in the main evaluation, as the paper states it. Do no arithmetic. If several sets are used, give the one used for the main attack results and name the others in the evidence.

**Q8a Inference cost** Values: *none*, *qualitative*, *measured*. measured = a number for latency, time, tokens, operations, memory, throughput or monetary cost of the defense.

**Q8b Overhead class** Values: *A*, *B*, *C*, *D*, *E*, *not applicable*. Several values can apply. A = adds tokens (prompt tokens, or extra generated reasoning tokens). B = adds one or more extra model passes or calls. C = evaluates several perturbed copies of the input. D = paid at training time. E = reads activations the forward pass already computes. Assign from how the defense works. “not applicable” when no specific defense is studied.

**Q9 Code or data released** Values: *yes*, *no*.

**Benchmarks and evaluations of existing defenses.** The same fields are coded for the evaluation that the paper runs or provides. For evaluations of existing defenses, the family field lists the families of the defenses evaluated.

# D The audited papers

Table S3 lists the 217 included papers with their codes on the main fields. The complete table, with all 24 fields and the evidence for every code, is in the data archive.

Table S3: The included papers and their main codes. Group: 200+ and 100+ are the two citation bands of the high-impact group, R the arXiv random sample, S the Scopus-only sample. Type: D defense, E evaluation of existing defenses, B benchmark. Attack (strongest level): St static, Lo optimized in the loop, Aw defense-aware, Wc assumed worst case, n/a no defense evaluated. Benign: R refusals measured, U task utility measured. Judge val.: own validation, cited earlier validation, human check without a figure. Cost: M measured, Q qualitative. A dot means no or none. Codes are those of the language-model coding.

| Paper | Group | Year | Type | Attack | Benign | Judge val. | Runs | Interval | Cost | Code |
|---|---|---|---|---|---|---|---|---|---|---|
| Alon and Kamfonas [2] | 200+ | 2023 | D | St | R | . | . | . | . | . |
| Bhardwaj and Poria [3] | 200+ | 2023 | D | St | U | own | . | . | . | y |
| Cao et al. [4] | 200+ | 2023 | D | Aw | R | . | . | . | M | . |
| Deng et al. [5] | 200+ | 2023 | D | St | U | own | y | . | . | y |
| Ding et al. [6] | 200+ | 2023 | D | St | . | . | . | . | Q | y |
| Ge et al. [7] | 200+ | 2023 | D | Lo | U | check | . | . | . | . |
| Huang et al. [8] | 200+ | 2023 | D | Lo | . | own | . | . | . | y |
| Inan et al. [9] | 200+ | 2023 | D | St | . | . | . | . | Q | y |
| Jain et al. [10] | 200+ | 2023 | E | Aw | R, U | . | y | . | Q | . |
| Kumar et al. [1] | 200+ | 2023 | D | Wc | R | . | y | y | M | y |
| Liu et al. [11] | 200+ | 2023 | B | St | R, U | . | . | . | . | y |
| Liu et al. [12] | 200+ | 2023 | B | St | . | check | . | . | . | . |
| Phute et al. [13] | 200+ | 2023 | D | St | R | . | . | . | Q | y |
| Rebedea et al. [14] | 200+ | 2023 | D | St | R | . | . | . | Q | y |
| Robey et al. [15] | 200+ | 2023 | D | Aw | U | . | y | y | M | y |
| Röttger et al. [16] | 200+ | 2023 | B | St | R | check | . | . | . | y |
| Toyer et al. [17] | 200+ | 2023 | B | St | R | . | . | . | . | y |
| Wang et al. [18] | 200+ | 2023 | B | St | R, U | check | y | y | . | y |

| Paper | Group | Year | Type | Attack | Benign | Judge val. | Runs | Interval | Cost | Code |
|---|---|---|---|---|---|---|---|---|---|---|
| Wei et al. [19] | 200+ | 2023 | D | Lo | U | check | y | . | M | . |
| Xie et al. [20] | 200+ | 2023 | D | Aw | U | own | y | y | Q | y |
| Yi et al. [21] | 200+ | 2023 | D | St | U | . | . | . | Q | y |
| Zhang et al. [22] | 200+ | 2023 | D | Aw | R, U | cited | . | y | Q | y |
| Andriushchenko et al. [23] | 200+ | 2024 | B | St | R, U | check | y | y | . | y |
| Chao et al. [24] | 200+ | 2024 | B | St | R | own | . | . | Q | y |
| Chen et al. [25] | 200+ | 2024 | D | Aw | U | check | . | y | . | y |
| Chen et al. [26] | 200+ | 2024 | D | Lo | U | . | y | y | . | y |
| Cui et al. [27] | 200+ | 2024 | B | St | R | . | . | y | . | y |
| Guan et al. [28] | 200+ | 2024 | D | St | R, U | check | . | y | Q | . |
| Han et al. [29] | 200+ | 2024 | D | St | R | own | . | . | . | y |
| Hines et al. [30] | 200+ | 2024 | D | St | U | . | . | . | . | . |
| Jiang et al. [31] | 200+ | 2024 | D | St | R, U | . | . | . | . | y |
| Luo et al. [32] | 200+ | 2024 | B | n/a | . | . | . | . | . | y |
| Mazeika et al. [33] | 200+ | 2024 | B | Lo | U | own | . | . | . | y |
| Qi et al. [34] | 200+ | 2024 | D | Lo | U | . | y | y | . | y |
| Samvelyan et al. [35] | 200+ | 2024 | D | Lo | U | own | y | y | . | . |
| Sheshadri et al. [36] | 200+ | 2024 | D | Lo | R, U | check | y | y | . | y |
| Souly et al. [37] | 200+ | 2024 | B | n/a | . | own | . | y | . | y |
| Wallace et al. [38] | 200+ | 2024 | D | St | R | . | . | y | . | . |
| Xie et al. [39] | 200+ | 2024 | B | St | . | own | y | y | . | y |
| Xu et al. [40] | 200+ | 2024 | D | St | U | . | . | . | M | y |
| Zeng et al. [41] | 200+ | 2024 | D | St | U | cited | y | . | . | . |
| Zeng et al. [42] | 200+ | 2024 | D | St | R | check | y | y | M | y |
| Zeng et al. [43] | 200+ | 2024 | D | St | . | . | . | . | Q | y |
| Zhan et al. [44] | 200+ | 2024 | B | n/a | . | . | . | . | . | y |
| Zhang et al. [45] | 200+ | 2024 | B | St | R, U | . | . | . | . | y |
| Zhou et al. [46] | 200+ | 2024 | D | Aw | U | . | . | . | M | . |
| Zou et al. [47] | 200+ | 2024 | D | Lo | R, U | check | . | . | Q | y |
| Debenedetti et al. [48] | 200+ | 2025 | D | St | R, U | . | . | y | M | y |
| Evtimov et al. [49] | 200+ | 2025 | B | St | U | . | . | . | . | y |
| Liu et al. [50] | 200+ | 2025 | D | Aw | R | . | . | . | M | y |
| Sharma et al. [51] | 200+ | 2025 | D | Aw | R | check | . | y | M | . |
| Zhan et al. [52] | 200+ | 2025 | E | Aw | . | . | . | y | . | y |
| Deng et al. [53] | 100+ | 2023 | D | St | U | own | . | . | . | y |
| Pedro et al. [54] | 100+ | 2023 | D | Aw | . | . | y | . | M | . |
| Piet et al. [55] | 100+ | 2023 | D | St | U | . | . | . | Q | y |
| Siththaranjan et al. [56] | 100+ | 2023 | D | St | U | . | . | . | . | y |
| Tu et al. [57] | 100+ | 2023 | B | n/a | . | . | . | . | . | y |
| Yu et al. [58] | 100+ | 2023 | E | Lo | . | . | . | . | . | y |
| Bhatt et al. [59] | 100+ | 2024 | B | n/a | R | . | y | . | . | y |
| Brahman et al. [60] | 100+ | 2024 | B | St | R, U | own | . | . | . | y |
| Cao et al. [61] | 100+ | 2024 | D | St | . | . | . | . | Q | y |
| Chi et al. [62] | 100+ | 2024 | D | Aw | R | . | . | . | . | y |
| Chu et al. [63] | 100+ | 2024 | B | St | . | own | . | . | . | . |
| Debenedetti et al. [64] | 100+ | 2024 | B | St | U | . | . | y | . | y |
| Ghosh et al. [65] | 100+ | 2024 | D | St | R, U | . | . | . | Q | . |
| Gou et al. [66] | 100+ | 2024 | D | St | R, U | check | . | . | . | y |
| Hung et al. [67] | 100+ | 2024 | D | St | R | . | y | y | Q | y |
| Ji et al. [68] | 100+ | 2024 | D | Lo | U | . | . | . | Q | . |
| Jia et al. [69] | 100+ | 2024 | D | St | U | . | . | . | Q | . |
| Lee and Tiwari [70] | 100+ | 2024 | D | Aw | . | . | y | . | . | . |
| Li et al. [71] | 100+ | 2024 | E | Lo | U | own | . | . | . | y |
| O'Brien et al. [72] | 100+ | 2024 | D | Lo | R, U | . | y | . | . | . |
| Paulus et al. [73] | 100+ | 2024 | D | Lo | U | . | y | . | . | y |
| Pi et al. [74] | 100+ | 2024 | D | St | R, U | . | . | . | Q | . |
| Tedeschi et al. [75] | 100+ | 2024 | B | n/a | . | own | . | . | . | y |
| Wang et al. [76] | 100+ | 2024 | D | St | U | own | . | . | M | y |
| Wang et al. [77] | 100+ | 2024 | D | Lo | U | . | . | . | M | y |
| Wang et al. [78] | 100+ | 2024 | D | St | U | . | . | . | M | y |
| Wu et al. [79] | 100+ | 2024 | D | St | U | . | . | . | M | y |
| Xhonneux et al. [80] | 100+ | 2024 | D | Lo | R, U | cited | . | . | . | y |

| Paper | Group | Year | Type | Attack | Benign | Judge val. | Runs | Interval | Cost | Code |
|---|---|---|---|---|---|---|---|---|---|---|
| Xie et al. [81] | 100+ | 2024 | D | St | R | . | . | . | Q | y |
| Xu et al. [82] | 100+ | 2024 | E | St | R, U | own | y | . | Q | y |
| Ye et al. [83] | 100+ | 2024 | B | n/a | . | . | . | . | . | y |
| Zhang et al. [84] | 100+ | 2024 | D | St | U | own | . | . | M | y |
| Zhao et al. [85] | 100+ | 2024 | D | Lo | U | own | y | y | . | y |
| Zhao et al. [86] | 100+ | 2024 | D | St | U | . | . | . | . | y |
| Zheng et al. [87] | 100+ | 2024 | D | St | R, U | . | y | . | . | y |
| Zong et al. [88] | 100+ | 2024 | D | Lo | R, U | own | . | . | . | y |
| Zverev et al. [89] | 100+ | 2024 | B | St | U | . | . | y | M | y |
| Łucki et al. [90] | 100+ | 2024 | E | Aw | U | . | . | . | . | y |
| Chen et al. [91] | 100+ | 2025 | D | St | R | . | . | . | M | y |
| Chennabasappa et al. [92] | 100+ | 2025 | D | St | R, U | . | . | . | M | y |
| Costa et al. [93] | 100+ | 2025 | D | St | U | . | y | y | M | y |
| Fan et al. [94] | 100+ | 2025 | D | St | U | . | y | . | . | y |
| Ghosh et al. [95] | 100+ | 2025 | D | St | R | . | y | y | . | . |
| Kim et al. [96] | 100+ | 2025 | D | St | U | . | . | . | M | y |
| Kuntz et al. [97] | 100+ | 2025 | B | n/a | U | own | . | . | . | y |
| Liu et al. [98] | 100+ | 2025 | D | St | . | . | . | . | M | y |
| Luo et al. [99] | 100+ | 2025 | D | St | R | . | . | . | M | y |
| Nasr et al. [100] | 100+ | 2025 | E | Aw | U | check | . | . | . | . |
| Rahman et al. [101] | 100+ | 2025 | D | Lo | U | own | . | . | . | y |
| Shi et al. [102] | 100+ | 2025 | D | Aw | U | . | . | . | . | y |
| Shi et al. [103] | 100+ | 2025 | D | Lo | R, U | . | . | . | Q | . |
| Tur et al. [104] | 100+ | 2025 | B | n/a | U | own | . | . | . | y |
| Zhao et al. [105] | 100+ | 2025 | E | St | R | . | . | . | Q | y |
| Zhao et al. [106] | 100+ | 2025 | D | St | R, U | . | . | . | M | y |
| Zhu et al. [107] | 100+ | 2025 | D | St | R, U | . | . | . | M | y |
| Liu et al. [108] | 100+ | 2026 | B | St | R | . | . | y | . | y |
| Lu et al. [109] | 100+ | 2026 | D | St | U | own | . | . | . | y |
| Schmotz et al. [110] | 100+ | 2026 | B | St | R, U | . | . | . | . | y |
| Hu et al. [111] | R | 2023 | D | St | . | . | . | . | M | . |
| Varshney et al. [112] | R | 2023 | B | St | R | own | . | . | Q | . |
| Chen et al. [113] | R | 2024 | E | St | U | cited | y | y | M | y |
| Chen et al. [114] | R | 2024 | D | St | U | . | . | . | . | . |
| Gupta et al. [115] | R | 2024 | B | St | R | . | . | . | M | y |
| Kumar et al. [116] | R | 2024 | E | Lo | . | . | . | . | . | . |
| Li et al. [117] | R | 2024 | B | St | U | . | . | . | . | y |
| Liu et al. [118] | R | 2024 | D | St | R, U | own | . | . | M | . |
| Wang et al. [119] | R | 2024 | B | St | R | own | . | . | . | y |
| Xu et al. [120] | R | 2024 | D | Lo | . | . | . | . | . | . |
| Atil et al. [121] | R | 2025 | E | St | . | own | . | . | . | . |
| Bansal and Mishra [122] | R | 2025 | D | St | . | . | . | . | Q | y |
| Cai et al. [123] | R | 2025 | D | St | R | . | . | . | . | . |
| Chen et al. [124] | R | 2025 | D | Aw | R, U | . | . | . | . | y |
| Chen et al. [125] | R | 2025 | D | Aw | U | . | y | y | M | y |
| Darm and Riccardi [126] | R | 2025 | D | St | . | own | y | . | . | y |
| Deng et al. [127] | R | 2025 | D | St | . | . | . | . | M | y |
| Garcia-Gasulla et al. [128] | R | 2025 | D | St | U | cited | . | . | . | y |
| Ghosh et al. [129] | R | 2025 | B | St | . | own | y | y | Q | y |
| Jia et al. [130] | R | 2025 | B | St | . | . | . | . | . | y |
| Knight et al. [131] | R | 2025 | B | St | R | own | . | . | . | y |
| Lu et al. [132] | R | 2025 | D | Lo | R, U | . | . | . | . | y |
| Maskey et al. [133] | R | 2025 | B | St | R, U | . | . | . | . | y |
| Meng and Zhang [134] | R | 2025 | D | Lo | R | . | y | y | . | . |
| Noever and Rosario [135] | R | 2025 | B | n/a | R | . | . | . | . | y |
| Panda and Rai [136] | R | 2025 | D | St | . | own | . | . | . | . |
| Patlan et al. [137] | R | 2025 | D | Lo | R, U | . | . | . | . | . |
| Pu et al. [138] | R | 2025 | D | St | R, U | . | . | . | M | . |
| Reddy and Reddy [139] | R | 2025 | D | St | . | . | . | . | M | y |
| Sun et al. [140] | R | 2025 | D | St | R, U | . | . | . | M | y |
| Tang et al. [141] | R | 2025 | D | St | R, U | . | . | . | M | . |
| Wang et al. [142] | R | 2025 | D | St | . | own | y | . | M | y |

| Paper | Group | Year | Type | Attack | Benign | Judge val. | Runs | Interval | Cost | Code |
|---|---|---|---|---|---|---|---|---|---|---|
| Wang et al. [143] | R | 2025 | D | St | R | . | . | . | M | . |
| Wang et al. [144] | R | 2025 | D | St | U | . | . | . | M | . |
| Yan et al. [145] | R | 2025 | D | Lo | R, U | . | . | . | . | y |
| Yang [146] | R | 2025 | E | St | . | own | . | . | . | y |
| Yin et al. [147] | R | 2025 | D | St | U | . | . | . | Q | . |
| Zhang et al. [148] | R | 2025 | D | St | R, U | . | . | . | Q | . |
| Zhu et al. [149] | R | 2025 | D | St | R, U | . | . | . | . | . |
| Abdelfattah et al. [150] | R | 2026 | D | St | R | . | y | y | M | . |
| Abdelnasser et al. [151] | R | 2026 | B | n/a | . | own | . | y | . | . |
| Ali et al. [152] | R | 2026 | D | Aw | R | . | y | y | . | y |
| Betser et al. [153] | R | 2026 | D | Aw | U | . | y | y | M | y |
| Chang et al. [154] | R | 2026 | D | St | U | . | . | . | M | y |
| Chen et al. [155] | R | 2026 | B | n/a | . | . | . | y | . | y |
| Cheng and Tsao [156] | R | 2026 | D | St | . | . | . | . | . | . |
| Das et al. [157] | R | 2026 | D | St | . | . | . | . | . | . |
| Day et al. [158] | R | 2026 | B | St | . | . | y | y | . | . |
| Fang et al. [159] | R | 2026 | B | n/a | . | . | . | . | . | y |
| Hong et al. [160] | R | 2026 | D | St | U | . | . | y | . | . |
| Islam et al. [161] | R | 2026 | D | St | R | . | y | y | M | . |
| Jin et al. [162] | R | 2026 | B | Lo | . | . | . | y | . | . |
| Kang et al. [163] | R | 2026 | D | St | R | . | . | . | M | . |
| Lan et al. [164] | R | 2026 | E | St | R | . | . | . | M | y |
| Lempinen et al. [165] | R | 2026 | B | n/a | . | own | . | y | . | y |
| Li et al. [166] | R | 2026 | D | Lo | U | . | . | y | Q | . |
| Li et al. [167] | R | 2026 | D | St | R | . | . | . | M | . |
| Liu et al. [168] | R | 2026 | D | Aw | U | . | . | . | M | y |
| Lu et al. [169] | R | 2026 | B | n/a | . | . | . | . | . | y |
| Monteuuis et al. [170] | R | 2026 | B | n/a | . | . | y | y | . | . |
| Naik et al. [171] | R | 2026 | B | St | R, U | own | . | . | . | . |
| Obidov et al. [172] | R | 2026 | D | Lo | R, U | own | . | y | M | . |
| Panchagnula et al. [173] | R | 2026 | D | St | . | cited | . | . | Q | . |
| Pattnayak and Chowdhuri [174] | R | 2026 | B | n/a | R | own | . | y | . | y |
| Paul and Nandy [175] | R | 2026 | D | Lo | R | . | . | . | M | . |
| Pratap et al. [176] | R | 2026 | E | St | . | check | . | y | Q | y |
| Rafy [177] | R | 2026 | D | Wc | R | . | . | y | M | . |
| Ranjan et al. [178] | R | 2026 | D | St | R | . | . | y | M | y |
| Sankar et al. [179] | R | 2026 | D | St | R, U | check | y | . | M | . |
| Shi et al. [180] | R | 2026 | D | Lo | R, U | check | y | y | M | . |
| Stepanov and Smechov [181] | R | 2026 | D | St | . | . | . | . | M | y |
| Talokar et al. [182] | R | 2026 | B | Lo | R, U | own | . | y | . | y |
| Wang and Saxena [183] | R | 2026 | B | Aw | R | . | y | y | Q | . |
| Wei et al. [184] | R | 2026 | B | Aw | . | . | y | . | . | . |
| Yang et al. [185] | R | 2026 | D | St | R, U | . | . | . | M | . |
| Yang et al. [186] | R | 2026 | D | St | R, U | . | . | . | . | . |
| Yu et al. [187] | R | 2026 | D | St | R | . | . | . | M | . |
| Zhao et al. [188] | R | 2026 | D | Lo | U | check | . | . | . | . |
| Zhao et al. [189] | R | 2026 | D | St | R, U | . | . | . | M | y |
| Zhou et al. [190] | R | 2026 | B | n/a | R | check | . | . | . | y |
| Zhu et al. [191] | R | 2026 | D | Aw | U | cited | . | . | M | . |
| Zverev et al. [192] | R | 2026 | D | Wc | R, U | . | y | y | M | y |
| Akdemir and Levy [193] | S | 2025 | E | St | . | . | . | . | . | . |
| Kim and Yoo [194] | S | 2025 | E | St | R | . | y | y | Q | . |
| Li et al. [195] | S | 2025 | D | St | U | . | . | . | M | . |
| Li et al. [196] | S | 2025 | D | St | . | . | . | . | M | . |
| Saad et al. [197] | S | 2025 | D | Lo | . | . | y | . | . | y |
| Sodankoor et al. [198] | S | 2025 | D | St | R | . | . | . | Q | . |
| Awal et al. [199] | S | 2026 | D | St | R | . | . | . | Q | . |
| Chugani [200] | S | 2026 | D | St | U | . | . | . | Q | . |
| Dao et al. [201] | S | 2026 | B | St | . | . | . | . | M | . |
| Gentyala et al. [202] | S | 2026 | D | St | R | . | y | . | M | y |
| He et al. [203] | S | 2026 | D | St | U | . | . | . | M | . |

| Paper | Group | Year | Type | Attack | Benign | Judge val. | Runs | Interval | Cost | Code |
|---|---|---|---|---|---|---|---|---|---|---|
| Ma et al. [204] | S | 2026 | E | St | U | . | . | . | Q | . |
| Majewski et al. [205] | S | 2026 | E | St | R | own | y | . | M | . |
| Malladi and Thamilarasu [206] | S | 2026 | B | St | . | . | . | . | . | y |
| Manohar [207] | S | 2026 | D | St | . | . | . | y | M | y |
| Martinelli and Ponti [208] | S | 2026 | D | St | . | . | . | . | . | y |
| Mou et al. [209] | S | 2026 | D | St | R, U | . | y | . | M | y |
| Singh [210] | S | 2026 | B | St | . | . | . | . | . | y |
| Szlobodnyik [211] | S | 2026 | D | St | U | . | y | . | M | y |
| Tan et al. [212] | S | 2026 | D | St | R | . | . | . | M | y |
| Vellosillo et al. [213] | S | 2026 | B | n/a | . | cited | . | . | . | y |
| Wadibhasme et al. [214] | S | 2026 | D | St | R | . | . | y | M | . |
| Wang and Li [215] | S | 2026 | D | St | R | . | . | . | M | . |
| Xue and He [216] | S | 2026 | B | St | R | . | . | . | . | y |
| Yin et al. [217] | S | 2026 | D | St | R, U | . | . | y | M | . |


\end{document}